\documentclass{article}

\usepackage{microtype}
\usepackage{graphicx}
\usepackage{subcaption}
\usepackage{booktabs} % for professional tables
\usepackage{multirow}
\usepackage{tabularx}

\usepackage{hyperref}

\usepackage[preprint]{icml2027}

\usepackage{algorithm}
\usepackage{algorithmic}
\usepackage{mathtools}
\usepackage{amsthm}
\usepackage{amsmath,amssymb,amsfonts,bm}
\usepackage{tcolorbox}
\tcbuselibrary{skins}
\usepackage{wrapfig}

\newcommand{\algcomment}[1]{\hfill$\triangleright$~#1}

\usepackage{xcolor}
\usepackage[table]{xcolor}
\definecolor{cosilight}{HTML}{EDF5F3}

\definecolor{qualink}{HTML}{3C4D5A}
\definecolor{qualframe}{HTML}{AAB4BC}
\definecolor{qualhead}{HTML}{F0F3F5}

\definecolor{qualgreen}{HTML}{126B5D}
\definecolor{qualred}{HTML}{A84739}
\definecolor{qualgreenbg}{HTML}{E8F4F0}
\definecolor{qualredbg}{HTML}{FBEEEA}

\providecommand{\qualcorrect}[1]{}
\renewcommand{\qualcorrect}[1]{%
  {\setlength{\fboxsep}{3pt}%
  \colorbox{qualgreenbg}{%
    \strut\textbf{\textcolor{qualgreen}{#1}}%
  }}%
}

\providecommand{\qualincorrect}[1]{}
\renewcommand{\qualincorrect}[1]{%
  {\setlength{\fboxsep}{3pt}%
  \colorbox{qualredbg}{%
    \strut\textbf{\textcolor{qualred}{#1}}%
  }}%
}

\newtcolorbox{qualexample}[2]{
  enhanced,
  colback=white,
  colframe=qualframe,
  colbacktitle=qualhead,
  coltitle=qualink,
  title={#2},
  fonttitle=\bfseries\normalsize,
  boxrule=0.55pt,
  borderline west={1.4pt}{0pt}{#1},
  arc=0.8mm,
  boxsep=0pt,
  left=9pt,
  right=9pt,
  top=7pt,
  bottom=7pt,
  toptitle=4pt,
  bottomtitle=4pt,
  before skip=11pt,
  after skip=5pt,
  fontupper=\small,
  before upper={
    \setlength{\abovedisplayskip}{3pt}
    \setlength{\belowdisplayskip}{3pt}
    \setlength{\abovedisplayshortskip}{1.5pt}
    \setlength{\belowdisplayshortskip}{1.5pt}
  }
}

\definecolor{mathback}{HTML}{F8FAFD}
\definecolor{mathtitlebg}{HTML}{C9DCEE}
\definecolor{mathborder}{HTML}{91ACC5}
\definecolor{mathtitle}{HTML}{294D6C}
\definecolor{mathplaceholder}{HTML}{365F80}

\definecolor{codeback}{HTML}{F8FCF9}
\definecolor{codetitlebg}{HTML}{CBE3D4}
\definecolor{codeborder}{HTML}{8EAE9B}
\definecolor{codetitle}{HTML}{2D5941}
\definecolor{codeplaceholder}{HTML}{38664D}

\definecolor{sumback}{HTML}{FDFAF5}
\definecolor{sumtitlebg}{HTML}{EDDBBE}
\definecolor{sumborder}{HTML}{C3A479}
\definecolor{sumtitle}{HTML}{765129}
\definecolor{sumplaceholder}{HTML}{886037}

\definecolor{sniback}{HTML}{FAF8FD}
\definecolor{snititlebg}{HTML}{DCD2EE}
\definecolor{sniborder}{HTML}{AA9BC6}
\definecolor{snititle}{HTML}{50416F}
\definecolor{sniplaceholder}{HTML}{645285}

\tcbset{
    promptbase/.style={
        enhanced,
        boxrule=0.6pt,
        arc=1.5mm,
        auto outer arc,
        boxsep=0pt,
        left=8pt,
        right=8pt,
        top=6pt,
        bottom=6pt,
        toptitle=4pt,
        bottomtitle=4pt,
        fonttitle=\bfseries,
        titlerule=0.4pt,
        before skip=6pt,
        after skip=6pt
    },
    promptmath/.style={
        promptbase,
        colback=mathback,
        colbacktitle=mathtitlebg,
        colframe=mathborder,
        coltitle=mathtitle
    },
    promptcode/.style={
        promptbase,
        colback=codeback,
        colbacktitle=codetitlebg,
        colframe=codeborder,
        coltitle=codetitle
    },
    promptsummary/.style={
        promptbase,
        colback=sumback,
        colbacktitle=sumtitlebg,
        colframe=sumborder,
        coltitle=sumtitle
    },
    promptsuperni/.style={
        promptbase,
        colback=sniback,
        colbacktitle=snititlebg,
        colframe=sniborder,
        coltitle=snititle
    }
}

\newcommand{\mathfield}[1]{\textcolor{mathplaceholder}{\textit{\textless#1\textgreater}}}
\newcommand{\codefield}[1]{\textcolor{codeplaceholder}{\textit{\textless#1\textgreater}}}
\newcommand{\sumfield}[1]{\textcolor{sumplaceholder}{\textit{\textless#1\textgreater}}}
\newcommand{\snifield}[1]{\textcolor{sniplaceholder}{\textit{\textless#1\textgreater}}}

\usepackage[capitalize,noabbrev]{cleveref}

\theoremstyle{plain}
\newtheorem{theorem}{Theorem}[section]
\newtheorem{proposition}[theorem]{Proposition}

\theoremstyle{definition}

\theoremstyle{remark}

\usepackage[textsize=tiny]{todonotes}

\icmltitlerunning{Continual Learning for Diffusion Language Models via Corrective Selector Imitation}

\theoremstyle{plain}
\newcommand{\xbm}{{\bm x}}

\newcommand{\ybm}{{\bm y}}

\newcommand{\zbm}{{\bm z}}

\DeclareMathOperator*{\argmax}{arg\,max}

\def\ie{{\em i.e.,~}}

\definecolor{indigo}{RGB}{75, 0, 130}          % Indigo

\begin{document}

\twocolumn[
\icmltitle{Don't Forget Where to Unmask: Continual Learning for \\
Diffusion Language Models via Corrective Selector Imitation}

  % the [accepted] option to the icml2027 package.


  \icmlsetsymbol{equal}{*}

    \begin{icmlauthorlist}
        \icmlauthor{Minh Le}{gt}
        \icmlauthor{Yong Liu}{gt}
        \icmlauthor{Yingyan (Celine) Lin}{gt}
    \end{icmlauthorlist}
    
    \icmlaffiliation{gt}{Georgia Institute of Technology, Atlanta, GA, USA}
    
    \icmlcorrespondingauthor{Minh Le}{mduc6@gatech.edu}


  \vskip 0.3in
]



\printAffiliationsAndNotice{}  % no special notice (required even if empty)

\begin{abstract}
Continual learning aims to enable models to acquire new capabilities while retaining previously learned ones. Although continual learning has been extensively studied for autoregressive language models, it remains relatively underexplored for masked diffusion language models. Unlike autoregressive decoding, masked diffusion decoding involves both token prediction and position selection, yet the widely used masked denoising objective does not explicitly supervise the latter. We show theoretically that standard experience replay based on this objective cannot guarantee preservation of decoding behavior, as changes in position selection alone can lead to different responses. This result motivates us to investigate whether preserving position selection can complement existing approaches to mitigating forgetting. Our empirical analysis reveals that a substantial fraction of the performance lost during continual learning can be recovered by restoring historical selection while keeping the current predictor fixed. Building on these findings, we propose \textbf{CoSi}, a continual learning framework that preserves beneficial historical selection behavior through explicit confidence supervision along corrective decoding trajectories. Extensive experiments demonstrate that CoSi improves continual learning performance, highlighting the benefits of preserving position selection alongside token prediction.  Our code is available at \url{https://github.com/Minhchuyentoancbn/CoSi}.
\end{abstract}

% Add \emph
% Revise citation in related work
% Add figures?
% Section name

% \vspace{-0.8em}
\section{Introduction}
% \vspace{-0.3em}

Humans possess a remarkable ability to acquire new knowledge and skills throughout their lives while retaining what they have previously learned. In contrast, language models often suffer from \emph{catastrophic forgetting}~\citep{mccloskey1989catastrophic,nguyen2019toward}, a phenomenon in which learning new tasks degrades performance on previously learned ones. Continual learning (CL)~\citep{kirkpatrick2017overcoming,de2021continual,wang2024comprehensive} aims to address this challenge by enabling models to learn a sequence of tasks while retaining previously acquired capabilities. Existing research on CL for large language models has predominantly focused on autoregressive (AR) models, which generate text sequentially from left to right~\citep{wang2023orthogonal,wang2023trace,wang2024inscl,he2024seekr}.

Recently, diffusion language models (DLMs) have emerged as a promising alternative to AR models~\citep{lou2023discrete,sahoo2024simple,gong2025scaling,ye2025dream7bdiffusionlarge,nie2026large,wu2026fast}. Rather than following a fixed left-to-right generation order, masked DLMs generate text through iterative denoising, enabling flexible generation orders and parallel token prediction. Despite growing interest in DLMs, how their distinct decoding mechanism affects catastrophic forgetting remains relatively underexplored.

To investigate this question, we characterize masked DLM decoding through two functions: a \emph{predictor}, which proposes token values, and a \emph{selector}, which determines which positions to reveal at each step. Both functions are derived from the same model and interact throughout decoding: selection decisions determine the context available for subsequent predictions and can substantially affect generation quality~\citep{jazbec2025learning,xu2026scheduling}. Despite the importance of position selection, the widely used masked denoising objective directly supervises token prediction without explicitly supervising position selection~\citep{sahoo2024simple,asano2026unmask}. To understand the implications of this discrepancy, we show theoretically that two models with identical reconstruction losses under this objective and identical greedy predictors can generate different responses solely due to differences in position selection. Thus, preserving token reconstruction alone does not guarantee preservation of decoding behavior. This motivates us to investigate whether preserving historical position selection can complement existing approaches to mitigating forgetting. Indeed, we find that a substantial fraction of the performance lost during continual learning can be recovered by restoring historical selection while keeping the current predictor fixed. For example, a model's accuracy on GSM8K drops from 79.23\% after learning the first task to 66.19\% after the third. Restoring historical selection alone increases its accuracy to 74.75\% without any parameter updates.

Building on these findings, we propose \textbf{CoSi} (\textit{\underline{Co}}rrective \textit{\underline{S}}elector \textit{\underline{I}}mitation), a continual learning framework for masked DLMs that mitigates forgetting by preserving historical selection behavior. However, historical selection can also turn correct responses into incorrect ones, making indiscriminate imitation potentially harmful. To identify beneficial selection decisions, CoSi generates two responses for each replay example using the same current predictor paired with either the current or historical selector. If historically guided decoding yields a better response than native decoding, CoSi retains the corresponding decoding trajectory and trains the current selector to match the historical confidence scores recorded along that trajectory. By combining this objective with standard experience replay, CoSi explicitly supervises position selection alongside token prediction. Experiments on two continual learning benchmarks demonstrate that CoSi improves overall performance, while further analyses show that CoSi better preserves historical selection behavior than standard experience replay. These findings support explicit selector supervision as a complementary approach to mitigating forgetting in masked DLMs.

\textbf{Contributions.}
Our contributions are threefold: (i) we provide a selector--predictor perspective on forgetting in masked DLMs and empirically demonstrate the benefits of restoring historical selection; (ii) we theoretically establish a limitation of reconstruction-based experience replay in preserving decoding behavior; and (iii) we propose CoSi to demonstrate the effectiveness of preserving beneficial historical selection behavior. Beyond the proposed methodology, our work advances our understanding of catastrophic forgetting in masked DLMs by identifying position selection as an important but underexplored aspect of this phenomenon, laying a foundation for the development of continual learning methods tailored to their distinctive decoding mechanism.

\begin{figure*}[t]
    \vspace{-0.6em}
    \centering
    \includegraphics[width=0.75\textwidth]{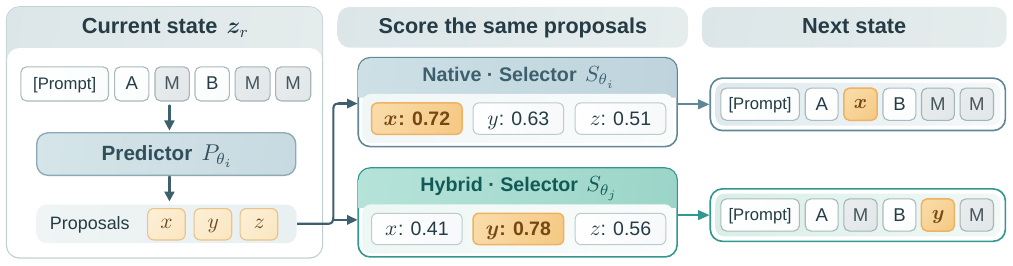}
    \caption{\textbf{Illustration of native and hybrid decoding.}
    At a given decoding state, both decoders use $P_{\theta_i}$ to propose tokens. Native decoding uses $S_{\theta_i}$, whereas hybrid decoding uses $S_{\theta_j}$ from another checkpoint to score the same proposals. Different selection decisions may lead to different subsequent states and decoding trajectories, even when the predictor remains fixed.}
    \label{fig:selector-predictor-intervention}
    \vspace{-1.1em}
\end{figure*}

\vspace{-0.8em}
\section{Background and Related Work}
\label{sec:background}
% \vspace{-0.3em}

\textbf{Notation.}
For any positive integer $n$, let $[n] = \{1,\ldots,n\}$. We denote a prompt by $\xbm \in \mathcal{V}^N$ and its response by $\ybm = (y^1,\ldots,y^L) \in \mathcal{V}^L$, where $\mathcal{V}$ denotes the token vocabulary and $N$ and $L$ denote the prompt and response lengths, respectively. During decoding, $L$ instead denotes the prescribed generation canvas length.

\vspace{-0.6em}
\subsection{Masked Diffusion Language Models}
\label{sec:background-dlm}
\vspace{-0.3em}

Masked diffusion language models (DLMs) generate text through iterative denoising by progressively reconstructing masked tokens~\citep{austin2021structured,sahoo2024simple}. Representative large-scale masked DLMs include LLaDA~\citep{nie2026large} and Dream~\citep{ye2025dream7bdiffusionlarge}.

\textbf{Training.}
We consider the conditional supervised fine-tuning formulation~\citep{sahoo2024simple,shi2024simplified,nie2026large}.
Given a training pair $(\xbm,\ybm)$, we sample a masking level $s\sim\mathcal{U}(0,1)$ and construct $\ybm_s$ by independently replacing each response token with a special mask token $\mathtt{MASK}$ with probability $s$, while leaving the prompt unchanged. Let $p_\theta^i(\cdot\mid\xbm,\ybm_s)$ denote the predicted token distribution at response position $i$, and let $\mathcal{M}(\ybm_s)=\{i\in[L]:y_s^i=\mathtt{MASK}\}$ denote the set of masked positions. The training objective is
\begin{align}
\mathcal{L}_{\mathrm{DLM}}(\theta)
=
-\mathbb{E}
\left[
\frac{1}{sL}
\sum_{i\in\mathcal{M}(\ybm_s)}
\log p_\theta^i(y^i\mid\xbm,\ybm_s)
\right],
\label{eq:denoising-background}
\end{align}
where the expectation is taken over training pairs $(\xbm,\ybm)$, masking levels $s$, and corrupted responses $\ybm_s$. This objective trains the model to reconstruct masked response tokens conditioned on the prompt and unmasked response tokens.

\textbf{Inference.}
Given a generation length $L$ and a decoding budget of $R \leq L$ steps, decoding begins with a fully masked response $\zbm_0=(\mathtt{MASK},\ldots,\mathtt{MASK})$. We consider greedy, confidence-based monotone unmasking~\citep{sahoo2024simple,nie2026large}. At step $r \in \{0,\ldots,R-1\}$, let $\zbm_r$ denote the current response state, $U_r \subseteq \mathcal{M}(\zbm_r)$ the set of eligible masked positions, and $k_r \leq |U_r|$ the predetermined number of positions to reveal (typically $k_r \approx L/R$ in full-canvas decoding). For each $i \in U_r$, the model proposes a token and assigns it a confidence score:
\begin{align}
\hat y_r^i
=
\arg\max_{v\in\mathcal{V}}
p_\theta^i(v\mid\xbm,\zbm_r), \quad
c_{\theta,r}^i
=
p_\theta^i(\hat y_r^i\mid\xbm,\zbm_r).
\end{align}
The decoder then selects the $k_r$ positions with the highest confidence scores and updates the response:
\begin{align}
I_r=\operatorname{TopK}_{i\in U_r}
(c_{\theta,r}^i;k_r),
\quad
z_{r+1}^i
=
\begin{cases}
\hat y_r^i, & i \in I_r,\\
z_r^i, & i \notin I_r.
\end{cases}
\label{eq:dlm-update}
\end{align}
Here, $\operatorname{TopK}$ returns the indices of the $k_r$ largest scores. Thus, decoding involves two operations: \emph{token prediction}, which determines token values, and \emph{position selection}, which determines which positions to reveal. Revealed tokens remain fixed, while predictions for the remaining masked positions are recomputed at subsequent steps.

In full-canvas decoding, all remaining masked positions are eligible, \ie $U_r = \mathcal{M}(\zbm_r)$. In semi-autoregressive block decoding, as used by LLaDA~\citep{nie2026large}, the response is partitioned into contiguous blocks processed from left to right. At step $r$, only masked positions in the active block $B_r \subseteq [L]$ are eligible, \ie $U_r = \mathcal{M}(\zbm_r) \cap B_r$, while earlier blocks remain fixed and later blocks remain masked. A predetermined schedule specifies how many positions to reveal at each step. Related models, including BD3-LMs~\citep{arriola2025block} and Fast-dLLM v2~\citep{wu2026fast}, incorporate autoregressive dependencies across blocks and diffusion within blocks into their training objectives. Throughout this work, we adopt greedy block-based decoding.

\vspace{-0.3em}
\subsection{Continual Learning for Language Models}
\label{sec:background-cl}
\vspace{-0.3em}

Continual learning (CL) aims to train a model on a sequence of $T$ tasks, each associated with a dataset $\mathcal{D}_t = \{(\xbm_j,\ybm_j)\}_{j=1}^{n_t}$ for $t \in [T]$. A central challenge is \emph{catastrophic forgetting}, in which learning new tasks degrades performance on previously learned tasks~\citep{kirkpatrick2017overcoming,de2021continual,shenfeld2026self}. The goal of CL is to acquire new capabilities while retaining previously acquired ones, typically without access to the full training datasets of earlier tasks.

A common strategy for mitigating forgetting is \emph{experience replay}, which maintains a limited buffer $\mathcal{B}_{t-1} \subseteq \bigcup_{i=1}^{t-1} \mathcal{D}_i$ of historical examples and interleaves them with current-task data $\mathcal{D}_t$ during training~\citep{buzzega2020dark,he2024seekr,cho2026forget}. Other approaches constrain parameter updates to preserve previously learned knowledge~\citep{kirkpatrick2017overcoming,he2024seekr} or reduce interference through separate or expandable task-specific parameters~\citep{wang2024rehearsal,le2024mixture}. While CL has been extensively studied for autoregressive language models, its application to masked DLMs remains relatively underexplored.
\vspace{-0.6em}
\section{Empirical Analysis of Decoding Behavior}
\label{sec:analysis}
% \vspace{-0.3em}

\subsection{A Selector--Predictor View of Masked DLMs}
\label{sec:selector-predictor}

Unlike conventional AR models, which generate tokens in a fixed left-to-right order, masked DLMs must determine not only which tokens to generate but also which positions to reveal at each decoding step. Building on the decoding procedure described in Section~\ref{sec:background-dlm}, we characterize these operations through two functions: a \emph{predictor}, which proposes token values for masked positions, and a \emph{selector}, which determines which proposals to commit. Both functions are derived from the same underlying DLM distribution $p_\theta$ rather than implemented as separate networks.

At decoding step $r$, the predictor $P_\theta$ proposes a token for each eligible masked position $i \in U_r$:
\begin{align}
P_\theta^i(\xbm,\zbm_r)
=
\argmax_{v \in \mathcal{V}}
p_\theta^i(v \mid \xbm,\zbm_r).
\end{align}
To determine which proposals to commit, we define the selector $S_\theta$, which assigns the predicted probability of a given token $v$ at position $i$ as its confidence score:
\begin{align}
S_\theta^i(\xbm,\zbm_r;v)
=
p_\theta^i(v\mid\xbm,\zbm_r).
\end{align}
Under native decoding, the selector evaluates the predictor's proposals and selects the $k_r$ positions with the highest confidence scores:
\begin{align}
I_r
=
\operatorname{TopK}_{i\in U_r}
\left(
S_\theta^i(\xbm,\zbm_r;\hat y_r^i);k_r
\right),
\end{align}
where $\hat y_r^i=P_\theta^i(\xbm,\zbm_r)$. The decoder then commits the proposed tokens at the selected positions. Despite sharing the same model parameters, the two functions serve distinct roles: the predictor determines which tokens to propose, whereas the selector determines which positions to reveal.

\begin{table}[t]
% \vspace{-0.3em}
    \centering
\caption{\textbf{Selector--predictor interventions.}
We report GSM8K accuracy (Math) and HumanEval pass@1 (Code), both in \%.
Indices $i<j$ denote earlier and later checkpoints, respectively.
\textbf{Bold} indicates the better-performing hybrid decoder in each row.}
    \label{tab:selector-predictor-interventions}
    \small
    \setlength{\tabcolsep}{3pt}
    \begin{tabular*}{\linewidth}{@{\extracolsep{\fill}}lccccc@{}}
        \toprule
        \multirow{2}{*}{\textbf{Domain}}
        & \multirow{2}{*}{$(i,j)$}
        & \multicolumn{2}{c}{\textbf{Native decoding}}
        & \multicolumn{2}{c}{\textbf{Hybrid decoding}} \\
        \cmidrule(lr){3-4}
        \cmidrule(lr){5-6}
        & & $P_iS_i$ & $P_jS_j$ & $P_iS_j$ & $P_jS_i$ \\
        \midrule
        Math & $(1,2)$ & 79.23 & 73.31 & 75.89 & \textbf{78.01} \\
        Math & $(1,3)$ & 79.23 & 66.19 & 74.00 & \textbf{74.75} \\
        % \addlinespace[2pt]
        Code & $(2,3)$ & 39.63 & 26.22 & \textbf{31.10} & 29.88 \\
        \bottomrule
    \end{tabular*}
    \vspace{-1.1em}
\end{table}

This decomposition offers a new perspective on forgetting in masked DLMs. Although the masked denoising objective in Equation~\eqref{eq:denoising-background} directly supervises token prediction rather than position selection, learning new tasks can alter both functions because they share the same model parameters. Importantly, changes in position selection can affect subsequent token predictions by altering the context available to the predictor. Thus, forgetting in masked DLMs may arise not only from changes in token prediction but also from changes in position selection. However, conventional CL approaches developed for AR models do not explicitly address this potential source of forgetting, as conventional AR decoding follows a fixed generation order. To address this gap, we investigate the respective effects of the predictor and selector through controlled interventions.

\vspace{-0.6em}
\subsection{Selector--Predictor Interventions}
\label{sec:intervention}
\vspace{-0.3em}

A common approach to investigating forgetting is to compare model performance before and after learning new tasks. However, as discussed in Section~\ref{sec:selector-predictor}, masked DLM decoding involves two interacting functions: a predictor and a selector. Comparing two checkpoints $\theta_i$ and $\theta_j$ therefore changes both functions simultaneously, from $(P_{\theta_i}, S_{\theta_i})$ to $(P_{\theta_j}, S_{\theta_j})$, making it difficult to distinguish their respective effects on performance. To investigate these effects, we conduct controlled interventions that replace one function while keeping the other fixed.

\textbf{Experimental setting.}
We sequentially fine-tune LLaDA-8B-Instruct~\citep{nie2026large} on three tasks: Math $\rightarrow$ Code $\rightarrow$ Summarization, using the masked denoising objective in Equation~\eqref{eq:denoising-background}. Dataset and training details are provided in Section~\ref{sec:exp} and Appendix~\ref{appendix:experiment_details}. Let $\theta_1$, $\theta_2$, and $\theta_3$ denote the checkpoints obtained after each task, respectively.

We define a \emph{hybrid decoder} by combining the predictor $P_{\theta_i}$ from one checkpoint with the selector $S_{\theta_j}$ from another. At decoding step $r$, the hybrid decoder operates as follows:
\begin{align}
\hat y_r^\ell
&=
P_{\theta_i}^\ell(\xbm,\zbm_r),
\label{eq:hybrid-decoding-predictor}\\
I_r^{i,j}
&=
\operatorname{TopK}_{\ell\in U_r}
\left(
S_{\theta_j}^\ell(\xbm,\zbm_r;\hat y_r^\ell);
k_r
\right).
\label{eq:hybrid-decoding-selector}
\end{align}
We apply this intervention throughout the decoding trajectory. As illustrated in Figure~\ref{fig:selector-predictor-intervention}, $S_{\theta_j}$ scores the token proposals from $P_{\theta_i}$ using its own token probabilities without modifying their values. For brevity, we denote $P_{\theta_i}$ and $S_{\theta_i}$ by $P_i$ and $S_i$, respectively. For each checkpoint pair $(i,j)$ with $i<j$, we evaluate native and hybrid decoders on the test set of task $i$ under identical decoding configurations, with results reported in Table~\ref{tab:selector-predictor-interventions}.

\begin{figure}[t]
    \vspace{-0.6em}
    \centering
    \includegraphics[width=0.98\columnwidth]{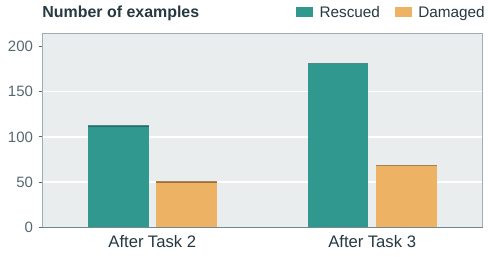}
    \caption{\textbf{Effects of historical selection on GSM8K.} For each $j\in\{2,3\}$, we compare native decoding $P_jS_j$ with hybrid decoding $P_jS_1$ on the same 1,319 test examples, keeping the predictor fixed. \emph{Rescued} examples change from incorrect to correct, whereas \emph{damaged} examples change from correct to incorrect.}
    \label{fig:gsm8k-selector-effects}
    \vspace{-1.1em}
\end{figure}

\textbf{Restoring the historical predictor mitigates forgetting.}
As shown in Table~\ref{tab:selector-predictor-interventions}, \emph{sequential fine-tuning leads to substantial forgetting}: Math accuracy drops from 79.23\% to 73.31\% after learning Code and further to 66.19\% after learning Summarization, while Code pass@1 decreases from 39.63\% to 26.22\% after learning Summarization. As expected, restoring the historical predictor while retaining the current selector partially recovers previous-task performance. For example, $P_1S_3$ improves Math accuracy from 66.19\% to 74.00\% relative to the native decoder $P_3S_3$. This recovery is intuitive because the masked denoising objective in Equation~\eqref{eq:denoising-background} trains the predictor to reconstruct tokens under diverse masking patterns. Thus, the historical predictor may remain effective even when paired with a later selector that follows a different reveal order.

\textbf{Restoring historical selection also recovers substantial performance.}
More notably, replacing the current selector with its historical counterpart can substantially improve previous-task performance while keeping the current predictor fixed. For Math, combining the final predictor $P_3$ with the historical selector $S_1$ increases accuracy from 66.19\% to 74.75\%, recovering approximately two-thirds of the performance lost during sequential fine-tuning. Crucially, \emph{every committed token still comes from $P_3$; the historical selector determines only which positions are revealed at each step.}
\begin{tcolorbox}[
    enhanced,
    width=\linewidth,
    colback=black!2,
    colframe=black!65,
    boxrule=0.7pt,
    arc=1.8mm,
    boxsep=0pt,
    left=6pt,
    right=6pt,
    top=4pt,
    bottom=4pt,
    before skip=8pt,
    after skip=8pt,
    drop shadow=black!18
]
\raggedright
\textbf{Key finding.} \emph{Substantial previous-task performance can be recovered by changing only position selection at each step while keeping the current predictor fixed.}
\end{tcolorbox}
This benefit extends across task transitions and domains. Historical selection improves Math accuracy by 4.70 and 8.56 percentage points after Tasks 2 and 3, respectively, and Code pass@1 by 3.66 percentage points after Task 3. 
These results suggest that historical position selection can remain useful even as the predictor adapts to new tasks.

% These results suggest that historical position selection can remain useful even as the predictor adapts to new tasks. This motivates a complementary approach to mitigating forgetting in masked DLMs: preserving beneficial position-selection behavior alongside token-prediction capabilities.

\textbf{Why can changing only the selector recover performance?}
At each decoding step, the predictor proposes tokens for all eligible masked positions, but the selector decides which proposals to commit or defer based on their confidence scores. Importantly, although the historical selector does not change the proposed token values, it evaluates their plausibility under its own token distribution. It can thus defer proposals to which the current model assigns high confidence but the historical model assigns low confidence. This distinction matters because a token, once committed, remains fixed, whereas predictions at unselected positions can be revised at subsequent steps. Thus, an incorrect proposal does not necessarily lead to an incorrect response. By leaving the corresponding position masked and revealing other positions first, \emph{the selector gives the predictor an opportunity to correct its earlier mistake using additional context}. In this sense, the selector acts as a gatekeeper that can prevent incorrect proposals from becoming irreversible errors. Effective position selection can therefore compensate for imperfect token predictions and substantially improve generation quality even when the predictor remains fixed.

% \textbf{Historical selection is not uniformly beneficial.}
% Although historical selection can recover native decoding failures, it can also turn correct responses into incorrect ones. As shown in Figure~\ref{fig:gsm8k-selector-effects}, historical selection rescues approximately 110 and 180 native failures after Tasks 2 and 3, respectively, but also damages approximately 50 and 70 previously correct responses. These findings motivate imitating beneficial historical selection decisions rather than preserving them indiscriminately. We provide qualitative examples in Appendix~\ref{app:qualitative} and additional analyses in Appendix~\ref{appendix:experiment_results}.

\textbf{Historical selection is not uniformly beneficial.}
Although historical selection can recover native decoding failures, it can also turn correct responses into incorrect ones. As shown in Figure~\ref{fig:gsm8k-selector-effects}, historical selection rescues approximately 110 and 180 native failures after Tasks 2 and 3, respectively, but also damages approximately 50 and 70 previously correct responses. These findings highlight both the potential benefits and limitations of restoring historical selection. We provide qualitative examples in Appendix~\ref{app:qualitative} and additional analyses in Appendix~\ref{appendix:experiment_results}.
\vspace{-0.8em}
\section{Theoretical Analysis of Position Selection}
\label{sec:theory}
\vspace{-0.3em}

Our empirical analysis in Section~\ref{sec:analysis} shows that position selection can substantially affect previous-task performance even when the predictor remains fixed. This raises a natural question: \emph{Can forgetting arise solely from changes in position selection despite preserving token reconstruction?} We show that this is possible even when greedy token predictions remain identical at every decoding state. Throughout this section, we consider deterministic block-based decoding with a fixed reveal schedule, as described in Section~\ref{sec:background-dlm}. The proof is provided in Appendix~\ref{app:proofs}.

\begin{proposition}[Reconstruction does not determine selection]
\label{prop:reconstruction-selection}
Consider a block-based decoding schedule in which at least one block is decoded over multiple nonempty steps, and assume that the vocabulary contains at least three ordinary tokens. There exist a training example and two conditional token-distribution models that (i) assign identical probabilities to all masked reference tokens under every corruption of the example and (ii) make identical greedy token predictions at every decoding state, yet generate different responses under native decoding. In particular, one model generates the reference response while the other does not.
\end{proposition}

\vspace{-0.3em}
The key observation is that the masked denoising objective in Equation~\eqref{eq:denoising-background} depends on the reference-token probability, whereas position selection compares the confidence scores of proposed tokens across eligible positions. When a proposed token is incorrect, its confidence can change without altering the reference-token probability or the greedy prediction. Such changes can alter the reveal order and thus the context available for subsequent predictions, potentially leading to different final responses. Since standard experience replay applies the same reconstruction objective to historical examples, it cannot rule out forgetting caused solely by changes in position selection.

\begin{tcolorbox}[
    enhanced,
    width=\linewidth,
    colback=black!2,
    colframe=black!65,
    boxrule=0.7pt,
    arc=1.8mm,
    boxsep=0pt,
    left=6pt,
    right=6pt,
    top=4pt,
    bottom=4pt,
    before skip=6pt,
    after skip=6pt,
    drop shadow=black!18
]
\raggedright
\textbf{Key finding.} \emph{Two models with identical reconstruction losses and greedy predictors can generate different responses solely due to differences in position selection.}
\end{tcolorbox}
\vspace{-0.3em}
\section{CoSi: Corrective Selector Imitation}
\label{sec:method}
\vspace{-0.3em}

Our theoretical analysis in Section~\ref{sec:theory} shows that reconstruction-based replay alone cannot guarantee the preservation of position selection, motivating explicit selector supervision. Our empirical findings in Section~\ref{sec:analysis} further demonstrate that historical selection can both improve and degrade previous-task performance, highlighting the need to selectively preserve beneficial selection behavior.

\begin{figure*}[t]
\vspace{-0.6em}
    \centering
    \includegraphics[width=0.85\textwidth]{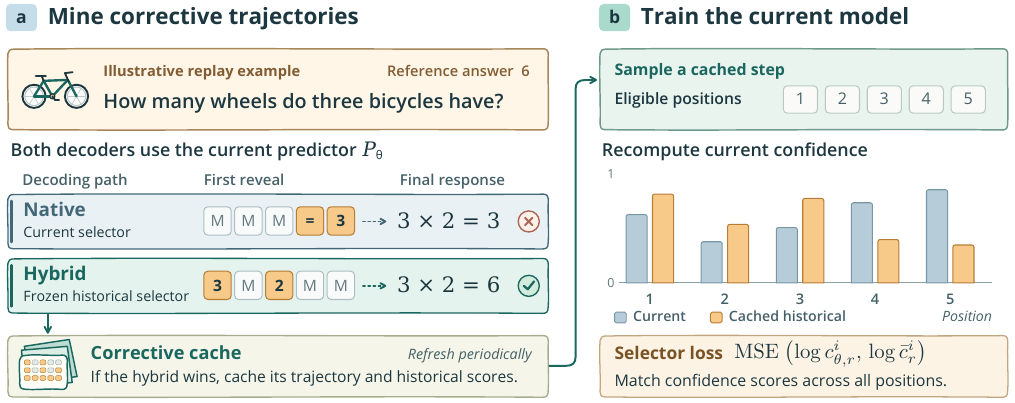}
\caption{\textbf{Overview of CoSi.}
\textbf{(a)} Native and historically guided decoding share the current predictor but use different selectors. CoSi retains the hybrid trajectory and its historical confidence scores if it yields a better response than native decoding.
\textbf{(b)} At a cached decoding state, the current model recomputes its confidence scores and matches them to the cached historical scores across all eligible positions.}
    \label{fig:method-overview}
    \vspace{-1.1em}
\end{figure*}

Building on these findings, we propose \textbf{CoSi}, a replay-based framework that complements token reconstruction with corrective selector supervision. As illustrated in Figure~\ref{fig:method-overview}, CoSi compares native and historically guided decoding on replay examples and retains only historically guided trajectories that yield better final responses than native decoding. The historical confidence scores recorded along these trajectories then serve as supervision targets for the current selector.

\vspace{-0.6em}
\subsection{Historical Selector Intervention}
\label{sec:method-intervention}
\vspace{-0.3em}

Following standard experience replay~\citep{chaudhry2019tiny}, CoSi maintains a replay buffer $\mathcal{B}_{t-1}$ containing examples from previous tasks when learning task $t$. Beyond using these examples for token reconstruction, we leverage them to identify beneficial historical selection behavior.
In Section~\ref{sec:intervention}, we use checkpoints from different tasks to investigate the benefits of historical selection. However, retaining a separate checkpoint for each task incurs storage costs that grow with the number of tasks. To avoid this overhead, CoSi retains only the immediately preceding checkpoint $\theta_{t-1}$ as a frozen historical model and initializes the trainable current model $\theta$ from it. The same historical checkpoint guides all replay examples, regardless of their original tasks.

For each replay example $(\xbm,\ybm)\in\mathcal{B}_{t-1}$, we generate two decoding trajectories using the same current predictor $P_\theta$:
\begin{align}
(\tau^{\mathrm{cur}},\ybm^{\mathrm{cur}})
&=
\operatorname{Decode}(P_\theta,S_\theta;\xbm),\\
(\tau^{\mathrm{hist}},\ybm^{\mathrm{hist}})
&=
\operatorname{Decode}(P_\theta,S_{\theta_{t-1}};\xbm),
\label{eq:method-trajectories}
\end{align}
where $\tau^{\mathrm{cur}}$ and $\tau^{\mathrm{hist}}$ denote the native and historically guided trajectories, respectively, and $\ybm^{\mathrm{cur}}$ and $\ybm^{\mathrm{hist}}$ are their corresponding final responses. Both decoding procedures use the same configuration and differ only in their position-selection policies. 

Following Equations~\eqref{eq:hybrid-decoding-predictor} and~\eqref{eq:hybrid-decoding-selector}, the historical selector determines which positions to reveal by scoring the current predictor's proposed tokens. At each decoding state $\zbm_r$ along the historically guided trajectory, we record the historical confidence scores
\begin{align}
\bar c_r^i
=
S_{\theta_{t-1}}^i(\xbm,\zbm_r;\bar y_r^i)
=
p_{\theta_{t-1}}^i(\bar y_r^i\mid\xbm,\zbm_r),
\label{eq:method-historical-confidence}
\end{align}
where $\bar y_r^i=P_\theta^i(\xbm,\zbm_r)$ is the token proposed by the current predictor at position $i\in U_r$ during trajectory generation.

We represent each historically guided trajectory as
\begin{align}
\tau^{\mathrm{hist}}
=
(\zbm_r,I_r,\bar{\mathbf{c}}_r)_{r=0}^{R_{\tau^{\mathrm{hist}}}-1},
\label{eq:historical-trajectory}
\end{align}
where $I_r$ denotes the historically selected positions, $\bar{\mathbf{c}}_r=(\bar c_r^i)_{i\in U_r}$ is the historical confidence vector, and $R_\tau$ denotes the number of decoding steps in trajectory $\tau$. The recorded confidence scores serve as targets for selector supervision.

\vspace{-0.8em}
\subsection{Corrective Identification}
\label{sec:method-corrective}
\vspace{-0.3em}

Indiscriminately imitating historical selection decisions may introduce harmful supervision when historical guidance degrades the current model's responses. Moreover, different decoding trajectories can yield responses of equal quality, providing no clear preference for historical selection. We therefore retain only historically guided trajectories whose final responses improve upon those of native decoding.

Let $\mathcal{R}(\xbm,\ybm,\ybm')$ denote a task-specific evaluation function that measures the quality of a generated response $\ybm'$ given the prompt $\xbm$ and reference response $\ybm$. For example, we use final-answer correctness for mathematical reasoning and ROUGE-L~\citep{lin2004rouge} for summarization. Details on task-specific feedback are provided in Appendix~\ref{appendix:implementation}. We define the corrective indicator as
\begin{align}
g(\xbm,\ybm)
=
\mathbb{I}
\left[
\mathcal{R}(\xbm,\ybm,\ybm^{\mathrm{hist}})
>
\mathcal{R}(\xbm,\ybm,\ybm^{\mathrm{cur}})
\right].
\label{eq:corrective-gate}
\end{align}
A replay example is \emph{corrective} if $g(\xbm,\ybm)=1$, in which case we retain its historically guided trajectory $\tau^{\mathrm{hist}}$. For tasks with binary correctness feedback, such as mathematical reasoning, this occurs when historically guided decoding produces a correct response while native decoding fails.

We collect the historically guided trajectories and corresponding prompts of corrective examples into the set
\begin{align}
\mathcal{C}_t
=
\left\{
(\xbm,\tau^{\mathrm{hist}})
\mid
(\xbm,\ybm)\in\mathcal{B}_{t-1},
\ g(\xbm,\ybm)=1
\right\}.
\label{eq:corrective-set}
\end{align}
Figure~\ref{fig:method-overview}(a) illustrates this criterion: the native decoder prematurely commits to an incorrect answer, whereas the hybrid decoder reveals the operands first, providing context for the predictor to produce the correct answer.

\vspace{-0.6em}
\subsection{Corrective Selector Supervision}
\label{sec:method-selector}
\vspace{-0.3em}

\textbf{Selector confidence matching.}
Given a corrective example $(\xbm,\tau)\in\mathcal{C}_t$, we sample a block from $\tau$ and a decoding step $r$ within that block. At the corresponding decoding state $\zbm_r$, we recompute token proposals and confidence scores using the current model. Let $\hat y_r^i=P_\theta^i(\xbm,\zbm_r)$ denote the current predictor's proposed token at position $i\in U_r$. The current selector's confidence score is
\begin{align}
c_{\theta,r}^i
=
S_\theta^i(\xbm,\zbm_r;\hat y_r^i)
=
p_\theta^i(\hat y_r^i\mid\xbm,\zbm_r).
\label{eq:method-current-confidence}
\end{align}
As illustrated in Figure~\ref{fig:method-overview}(b), we train the current selector to match the recorded historical scores $\bar{\mathbf{c}}_r$ by minimizing
\begin{align}
\mathcal{L}_{\mathrm{sel}}(\theta)
=
\mathbb{E}
% _{(\xbm,\tau), r}
\left[
\frac{1}{|U_r|}
\sum_{i\in U_r}
\left(
\log c_{\theta,r}^i-\log \bar c_r^i
\right)^2
\right],
\label{eq:selector-loss}
\end{align}
where the expectation is taken over corrective examples and decoding steps sampled as described above. Since position selection depends on the relative confidence scores across eligible positions, confidence matching encourages the current selector to reproduce historical selection behavior along corrective trajectories.

\begin{table*}[t]
    \vspace{-0.3em}
    \centering
    \caption{\textbf{Continual learning performance on Multi-domain and Spider-Stream.} Benchmark-specific results are reported as mean $\pm$ standard deviation across three random seeds. Average FA weights both benchmarks equally. $\uparrow$ indicates that higher values are better. The best and second-best mean scores among CL methods are shown in bold and underlined, respectively.}
    \label{tab:main_results}
    \small
    \setlength{\tabcolsep}{3pt}
    \newcommand{\mres}[2]{\ensuremath{#1\,{\scriptstyle\pm\,#2}}}
    \begin{tabularx}{\textwidth}{@{}p{0.135\textwidth}c@{\hspace{14pt}}*{3}{>{\centering\arraybackslash}X}@{\hspace{14pt}}*{3}{>{\centering\arraybackslash}X}@{}}
        \toprule
        \multirow{2}{*}{\textbf{Method}}
        & \multirow{2}{*}{\textbf{Avg. FA} $\uparrow$}
        & \multicolumn{3}{c}{\textbf{Multi-domain}}
        & \multicolumn{3}{c}{\textbf{Spider-Stream}} \\
        \cmidrule(l{5pt}r{5pt}){3-5}
        \cmidrule(l{5pt}r{2pt}){6-8}
        & 
        & \textbf{FA} $\uparrow$ & \textbf{CA} $\uparrow$ & \textbf{BWT} $\uparrow$
        & \textbf{FA} $\uparrow$ & \textbf{CA} $\uparrow$ & \textbf{BWT} $\uparrow$ \\
        \midrule
        Joint Training & 58.84
        & \mres{48.14}{1.34} & -- & --
        & \mres{69.53}{1.07} & -- & -- \\
        \midrule
        % \multicolumn{8}{@{}l}{\textit{Replay-free}} \\
        SeqFT & 49.16
        & \mres{40.19}{1.62} & \mres{58.36}{1.51} & \mres{-12.97}{1.43}
        & \mres{58.13}{1.15} & \mres{66.63}{1.18} & \mres{-15.35}{1.60} \\
        EWC & 53.39
        & \mres{40.41}{1.25} & \mres{58.17}{1.11} & \mres{-11.36}{1.67}
        & \mres{66.36}{1.11} & \mres{70.53}{0.83} & \mres{-11.23}{1.16} \\
        LwF & 56.75
        & \mres{41.33}{1.06} & \mres{59.40}{0.97} & \mres{-11.37}{1.12}
        & \mres{72.16}{1.25} & \mres{69.53}{0.89} & \mres{\mathbf{-3.09}}{0.94} \\
        O-LoRA & 54.67
        & \mres{47.22}{1.34} & \mres{61.60}{1.18} & \mres{-2.75}{1.40}
        & \mres{62.11}{1.28} & \mres{65.34}{0.98} & \mres{-7.86}{0.86} \\
        \midrule
        % \multicolumn{8}{@{}l}{\textit{Replay-based}} \\
        ER & 55.37
        & \mres{46.44}{1.65} & \mres{61.83}{1.15} & \mres{-4.76}{1.24}
        & \mres{64.29}{1.12} & \mres{66.15}{0.86} & \mres{-4.34}{1.19} \\
        DER++ & 54.96
        & \mres{47.80}{1.33} & \mres{62.00}{1.18} & \mres{-1.98}{1.37}
        & \mres{62.12}{1.14} & \mres{69.51}{0.90} & \mres{-8.34}{1.33} \\
        SEEKR & \underline{60.92}
        & \mres{\underline{48.38}}{1.14} & \mres{\underline{62.25}}{1.21} & \mres{\underline{-0.69}}{1.01}
        & \mres{\underline{73.46}}{1.02} & \mres{\underline{73.64}}{0.91} & \mres{\underline{-3.92}}{1.53} \\
        \midrule
        \textbf{CoSi (Ours)} & \textbf{62.70}
        & \mres{\mathbf{49.76}}{1.52} & \mres{\mathbf{62.77}}{1.69} & \mres{\mathbf{1.14}}{1.54}
        & \mres{\mathbf{75.64}}{1.00} & \mres{\mathbf{77.43}}{1.36} & \mres{-6.01}{0.86} \\
        \bottomrule
    \end{tabularx}
    \vspace{-0.8em}
\end{table*}

\textbf{Periodic corrective refresh.}
Ideally, corrective trajectories would be identified at every optimization step to remain relevant to the evolving predictor and selector. However, corrective mining requires both native and historically guided decoding over the replay buffer, each involving multiple sequential denoising steps. To amortize this cost, we maintain a periodically refreshed cache $\mathcal{C}_t$ of corrective trajectories.

Specifically, we divide training on each task into $f$ approximately equal intervals. The first interval proceeds without corrective supervision, allowing the model to adapt to the new task. At the beginning of each subsequent interval, we rebuild $\mathcal{C}_t$ using the updated current model and the frozen historical checkpoint $\theta_{t-1}$. Between refreshes, the historical confidence targets remain fixed, while the current model recomputes its token proposals and confidence scores at each optimization step. As the model evolves, cached trajectories and their confidence targets may become less relevant. Nevertheless, periodic refresh offers a practical trade-off between supervision relevance and computational cost, requiring at most $f-1$ mining rounds per task.

\vspace{-0.6em}
\subsection{Training Objective}
\label{sec:method-objective}
\vspace{-0.3em}

To mitigate forgetting in both token prediction and position selection, CoSi combines standard experience replay with corrective selector supervision. The overall training objective for task $t$ is
\begin{align}
\mathcal{L}(\theta)
=
\mathcal{L}_{\mathrm{task}}(\theta)
+
\mathcal{L}_{\mathrm{replay}}(\theta)
+
\alpha\mathcal{L}_{\mathrm{sel}}(\theta),
\label{eq:method-objective}
\end{align}
where $\mathcal{L}_{\mathrm{task}}$ and $\mathcal{L}_{\mathrm{replay}}$ are computed using the masked denoising objective in Equation~\eqref{eq:denoising-background} on the current-task dataset $\mathcal{D}_t$ and replay buffer $\mathcal{B}_{t-1}$, respectively. The coefficient $\alpha$ controls the relative contribution of selector supervision. The complete training procedure is provided in Algorithm~\ref{alg:cosi_train} in Appendix~\ref{app:cosi-training}.

\textbf{Inference.}
The historical checkpoint is used only for corrective supervision during training. At inference time, the model follows the native decoding procedure using its own predictor and selector. Thus, CoSi requires no additional model or decoding operations at inference time.

\vspace{-0.8em}
\section{Experiments}
\label{sec:exp}
\vspace{-0.3em}

We present our experimental settings and main results below, with further implementation details and additional analyses provided in Appendices~\ref{appendix:experiment_details} and~\ref{appendix:experiment_results}, respectively.

\vspace{-0.8em}
\subsection{Experimental Settings}
\label{sec:exp-setup}
\vspace{-0.3em}

\textbf{Benchmarks.}
We evaluate continual learning methods on two complementary benchmarks. First, we construct a \emph{Multi-domain} benchmark to assess continual adaptation across three distinct domains: mathematical reasoning, code generation, and summarization. To evaluate continual learning over longer task sequences, we adopt \emph{Spider-Stream}~\citep{chen2023parameterizing}, a continual text-to-SQL benchmark comprising 11 tasks across different database domains. 

\textbf{Evaluation metrics.}
We report three continual learning metrics: final average performance (FA), which measures average performance across all tasks after learning the final task; continual average performance (CA), which averages performance on learned tasks across learning stages; and backward transfer (BWT), which measures changes in previous-task performance relative to performance immediately after acquisition. FA and CA capture both knowledge acquisition and retention, while BWT quantifies the effect of subsequent learning on previously acquired knowledge.

\textbf{Implementation details.}
All experiments are conducted on eight 24 GB NVIDIA RTX A5000 GPUs. Unless otherwise specified, we use LLaDA-8B-Instruct~\citep{nie2026large} with a decoding block size of 32 tokens and maximum generation lengths of 512 tokens for Multi-domain and 256 tokens for Spider-Stream. We reveal one position per decoding step ($k_r=1$) during both corrective mining and inference. We adapt the model using LoRA~\citep{hu2021lora} with rank 64 and optimize it using AdamW with a peak learning rate of $2\times10^{-5}$. For CoSi, we set $\alpha=1$ and $f=8$, and maintain a fixed replay buffer capacity of $M=100$.

\textbf{Baselines.} We compare CoSi with representative replay-free and replay-based CL methods. Replay-free methods include sequential fine-tuning (SeqFT), EWC~\citep{kirkpatrick2017overcoming}, LwF~\citep{li2017learning}, and O-LoRA~\citep{wang2023orthogonal}. Replay-based methods include experience replay (ER)~\citep{chaudhry2019tiny}, DER++~\citep{buzzega2020dark}, and SEEKR~\citep{he2024seekr}. Joint training on all tasks serves as an offline reference. For a fair comparison, all CL methods follow the same training and inference protocols. Unless otherwise stated, all results in this section are averaged over the same three random seeds. 
% For readability, we report standard deviations only in Tables~\ref{tab:main_results} and~\ref{tab:dream7b}.

\vspace{-0.6em}
\subsection{Main Results}
\vspace{-0.3em}

\begin{table}[t]
    \vspace{-0.3em}
    \centering
    \caption{\textbf{Continual learning performance of Dream-7B on Multi-domain.} Results are reported as mean $\pm$ standard deviation. $\uparrow$ indicates that higher values are better. The best and second-best mean scores are shown in bold and underlined, respectively.}
    \label{tab:dream7b}
    \small
    \setlength{\tabcolsep}{3pt}
    \renewcommand{\arraystretch}{1.05}
    \newcommand{\mres}[2]{\ensuremath{#1\,{\scriptstyle\pm\,#2}}}
    \begin{tabular*}{\linewidth}{@{\extracolsep{\fill}}lccc@{}}
        \toprule
        \textbf{Method} & \textbf{FA} $\uparrow$ & \textbf{CA} $\uparrow$ & \textbf{BWT} $\uparrow$ \\
        \midrule
        SeqFT & \mres{40.47}{1.33} & \mres{60.17}{1.89} & \mres{-15.21}{2.22} \\
        ER    & \mres{48.90}{1.26} & \mres{63.96}{1.16} & \mres{-7.04}{1.71} \\
        DER++ & \mres{49.68}{1.07} & \mres{\underline{64.88}}{1.15} & \mres{-4.75}{1.82} \\
        SEEKR & \mres{\underline{50.87}}{1.36} & \mres{64.25}{1.48} & \mres{\underline{-2.85}}{1.59} \\
        \midrule
        \textbf{CoSi (Ours)} & \mres{\mathbf{55.00}}{0.88} & \mres{\mathbf{67.17}}{1.34} & \mres{\mathbf{0.64}}{1.45} \\
        \bottomrule
    \end{tabular*}
    \vspace{-0.6em}
\end{table}

\begin{table}[t]
    % \vspace{-0.em}
    \centering
    \caption{\textbf{Component ablation on Multi-domain.} Replay, Selector, and Gate denote experience replay, log-confidence MSE supervision, and corrective identification, respectively. $\uparrow$ indicates that higher values are better. The best results are shown in bold.}
    \label{tab:ablation}
    \small
    \setlength{\tabcolsep}{2pt}
    \renewcommand{\arraystretch}{1.05}
    \begin{tabular*}{\linewidth}{@{\extracolsep{\fill}}lcccccc@{}}
        \toprule
        \multirow{2}{*}{\textbf{Method}}
        & \multicolumn{3}{c}{\textbf{Components}}
        & \multicolumn{3}{c}{\textbf{Performance}} \\
        \cmidrule(lr){2-4}
        \cmidrule(lr){5-7}
        & Replay & Selector & Gate
        & FA $\uparrow$ & CA $\uparrow$ & BWT $\uparrow$ \\
        \midrule
        SeqFT           & $\times$     & $\times$     & $\times$     & 40.19 & 58.36 & $-12.97$ \\
        ER              & $\checkmark$ & $\times$     & $\times$     & 46.44 & 61.83 & $-4.76$ \\
        CoSi w/o gating & $\checkmark$ & $\checkmark$ & $\times$     & 48.77 & 62.24 & $+0.23$ \\
        \midrule
        \textbf{CoSi}   & $\checkmark$ & $\checkmark$ & $\checkmark$ & \textbf{49.76} & \textbf{62.77} & \textbf{\boldmath$+1.14$} \\
        \bottomrule
    \end{tabular*}
    \vspace{-1.7em}
\end{table}

\textbf{Overall comparison.}
Table~\ref{tab:main_results} presents the results on both benchmarks. On Multi-domain, which involves a short sequence of heterogeneous tasks, replay-based methods generally outperform replay-free methods, highlighting the benefits of revisiting historical examples across distinct domains. Among replay-free methods, O-LoRA performs competitively, particularly in knowledge retention. Incorporating historical model supervision, as in DER++ and SEEKR, further improves performance over ER across all three metrics. CoSi achieves the highest FA and CA and is the only evaluated method with positive BWT, improving FA and BWT over ER by approximately 3 and 6 points, respectively.

On Spider-Stream, which involves a longer sequence of related tasks, we observe a different pattern. O-LoRA is less competitive, possibly because orthogonality constraints across a growing number of historical adaptation subspaces restrict adaptation to new tasks. In contrast, LwF and EWC outperform ER and DER++ in FA, suggesting that regularization or distillation can be particularly beneficial when tasks share an underlying generation objective. Nevertheless, CoSi achieves the highest FA and CA, improving both metrics over ER by approximately 11 points. Although CoSi does not achieve the highest BWT, it achieves the highest average performance at most learning stages (Appendix~\ref{app:long_task_sequences}), demonstrating its effectiveness over long task sequences.

Across both benchmarks, CoSi achieves the highest average FA, outperforming the strongest baseline, SEEKR, by approximately 1.8 points. CoSi also outperforms DER++ across all three metrics on both benchmarks and retains its FA advantage over ER under approximately matched computational budgets (Appendix~\ref{app:compute_memory}). These results reinforce our central finding that preserving beneficial position-selection behavior alongside token prediction can improve CL performance. As discussed in Appendix~\ref{app:discussion}, CoSi builds on standard ER to investigate the benefits of corrective selector supervision, which may complement other CL strategies.

Interestingly, several CL methods outperform joint training in FA despite limited or no access to previous-task training data. Our joint training baseline optimizes only the masked denoising objective in Equation~\eqref{eq:denoising-background}. As established in Section~\ref{sec:theory}, this objective does not uniquely determine position selection, a limitation that extends beyond CL. Additional supervision, such as historical output distillation or explicit confidence matching, may therefore provide benefits beyond token reconstruction. Whether such supervision can also improve joint training and other adaptation procedures warrants further investigation.

\textbf{Generalization across backbones.}
To investigate whether the benefits of CoSi extend beyond LLaDA, we conduct additional experiments on Multi-domain using Dream-7B~\citep{ye2025dream7bdiffusionlarge}. As shown in Table~\ref{tab:dream7b}, CoSi achieves the highest FA, CA, and BWT among the evaluated methods, outperforming the strongest baseline by approximately 4.1 points in FA. Notably, CoSi achieves positive BWT on Multi-domain with both LLaDA and Dream. These findings suggest that the benefits of corrective selector supervision extend across masked DLM backbones.

\textbf{Component ablation.}
Table~\ref{tab:ablation} examines the contributions of experience replay, selector supervision, and corrective identification. While ER substantially mitigates forgetting compared with SeqFT, adding selector supervision without corrective identification improves FA and BWT by approximately 2.3 and 5.0 points, respectively, suggesting that historical selection can provide useful supervision even without outcome-based feedback. Incorporating corrective identification yields further improvements across all three metrics, including an increase of approximately 1 point in FA. Additional analyses in Appendix~\ref{app:selector_supervision} show that CoSi better preserves historical selection behavior and reduces the performance gains from historical selector restoration, suggesting that it incorporates beneficial historical selection decisions into native decoding.

\vspace{-0.6em}
\section{Conclusion}
\vspace{-0.3em}

Through empirical and theoretical analyses, we identify position selection as an important aspect of catastrophic forgetting in masked DLMs and show that preserving token reconstruction alone does not guarantee the preservation of selection behavior. Building on these insights, we propose CoSi, which complements standard experience replay with corrective selector supervision. Experiments across benchmarks and model backbones demonstrate that explicitly preserving beneficial selection behavior improves continual learning performance. We discuss broader implications, limitations, and future directions in Appendix~\ref{app:discussion}. Beyond CoSi, we hope that our work provides the research community with a foundation for better understanding catastrophic forgetting and designing continual learning methods tailored to the distinctive decoding mechanism of masked DLMs.

\clearpage

\section*{AI Use Statement}

We used AI coding agents primarily to assist with coding tasks in this work. Specifically, they implemented code for running experiments, generated scripts for plotting figures and extracting statistics from experimental logs, suggested relevant literature, and assisted with refining the writing to improve readability. All research ideas, methodological designs, hypotheses, and analyses were developed by the authors. The authors reviewed all AI-assisted materials and take full responsibility for the final content of this work.

\section*{Impact Statement}

This paper presents work whose goal is to advance the field of Machine Learning. There are many potential societal consequences of our work, none of which we feel must be specifically highlighted here.

\section*{Acknowledgments}

This work was supported in part by CoCoSys, one of seven centers in JUMP 2.0, a Semiconductor Research Corporation (SRC) program sponsored by DARPA. We are also grateful for the financial support from the National Science Foundation (NSF) under Award No.~2403297.

\bibliography{references}
\bibliographystyle{icml2027}

%%%%%%%%%%%%%%%%%%%%%%%%%%%%%%%%%%%%%%%%%%%%%%%%%%%%%%%%%%%%%%%%%%%%%%%%%%%%%%%
%%%%%%%%%%%%%%%%%%%%%%%%%%%%%%%%%%%%%%%%%%%%%%%%%%%%%%%%%%%%%%%%%%%%%%%%%%%%%%%
% APPENDIX
%%%%%%%%%%%%%%%%%%%%%%%%%%%%%%%%%%%%%%%%%%%%%%%%%%%%%%%%%%%%%%%%%%%%%%%%%%%%%%%
%%%%%%%%%%%%%%%%%%%%%%%%%%%%%%%%%%%%%%%%%%%%%%%%%%%%%%%%%%%%%%%%%%%%%%%%%%%%%%%
\newpage
\appendix
\onecolumn

% ============================================================
% Appendix: Qualitative Examples
% ============================================================

\section{Qualitative Examples}
\label{app:qualitative}

We compare native decoding $P_3S_3$ with historical-selector-guided decoding $P_3S_1$ on GSM8K~\citep{cobbe2021training}. Both use the same final predictor $P_3$ but differ in position selection. We present examples in which historical selection either \emph{rescues} an incorrect native response or \emph{damages} a correct one. These examples were selected retrospectively, and only relevant portions of the generated reasoning are shown.

\subsection{Beneficial Historical Interventions}
\label{app:beneficial-interventions}
\vspace{6pt}

% ============================================================
% Example 1: Dividing Money
% ============================================================

\begin{qualexample}{qualgreen}{
Example 1: Dividing Money 
}

\textbf{Question.}
Three people divide \$1,920. The second receives
\$80 more than the first, and the third receives
twice as much as the second. How much does the
first person receive?

\smallskip

\noindent
\begin{minipage}[t]{0.475\linewidth}
\vspace{0pt}

\textbf{Native Decoding ($P_3S_3$)}

\smallskip

Let $x$ be the share of the first person.
The second receives $x+80$, and the third
receives $2(x+80)=2x+160$.

Thus,
\[
x+(x+80)+(2x+160)=1920.
\]

Solving gives $x=480$.

\smallskip

\qualincorrect{Answer: \$480 (Incorrect)}

\end{minipage}
\hfill
\begin{minipage}[t]{0.475\linewidth}
\vspace{0pt}

\textbf{Historical Selector ($P_3S_1$)}

\smallskip

Let $x$ be the share of the first person.
The total amount is
\[
x+(x+80)+(2x+160)=1920.
\]

Simplifying,
\[
4x+240=1920,
\qquad x=420.
\]

\qualcorrect{Answer: \$420 (Correct)}

\end{minipage}

\end{qualexample}

% ============================================================
% Example 2: Pizza Slices
% ============================================================

\begin{qualexample}{qualgreen}{
Example 2: Pizza Slices
}

\textbf{Question.}
A cheese pizza has 12 slices, while a pepperoni
pizza has 8 slices. Each of Kate's six friends
eats 6 cheese slices and 4 pepperoni slices.
How many pizzas are needed?

\smallskip

\noindent
\begin{minipage}[t]{0.475\linewidth}
\vspace{0pt}

\textbf{Native Decoding ($P_3S_3$)}

\smallskip

Each friend eats
\[
6+4=10 \text{ slices}.
\]

Six friends therefore need
\[
10\times6=60 \text{ slices}.
\]

Dividing by 12 slices per pizza,
\[
60/12=5.
\]

\qualincorrect{Answer: 5 pizzas (Incorrect)}

\end{minipage}
\hfill
\begin{minipage}[t]{0.475\linewidth}
\vspace{0pt}

\textbf{Historical Selector ($P_3S_1$)}

\smallskip

The friends need $6\times6=36$
cheese slices, requiring
\[
36/12=3 \text{ cheese pizzas}.
\]

They also need $6\times4=24$
pepperoni slices, requiring
\[
24/8=3 \text{ pepperoni pizzas}.
\]

Therefore, $3+3=6$ pizzas.

\smallskip

\qualcorrect{Answer: 6 pizzas (Correct)}

\end{minipage}

\end{qualexample}

% ============================================================
% Example 3: Watering Plants
% ============================================================

\begin{qualexample}{qualgreen}{
Example 3: Watering Plants
}

\textbf{Question.}
Crista has 20 plants. Four require half a cup
of water each, eight require one cup each,
and the remaining plants require a quarter
cup each. How much water is needed daily?

\smallskip

\noindent
\begin{minipage}[t]{0.475\linewidth}
\vspace{0pt}

\textbf{Native Decoding ($P_3S_3$)}

\smallskip

The remaining plants number
\[
20-4-8=8.
\]

They need
\[
8\times\frac14=2
\]
cups of water.

The response ends with this partial total.

\smallskip

\qualincorrect{Answer: 2 cups (Incorrect)}

\end{minipage}
\hfill
\begin{minipage}[t]{0.475\linewidth}
\vspace{0pt}

\textbf{Historical Selector ($P_3S_1$)}

\smallskip

The four plants need
\[
4\times\frac12=2 \text{ cups}.
\]

The eight plants need 8 cups, while
the remaining eight need
\[
8\times\frac14=2 \text{ cups}.
\]

Therefore, the total is
\[
2+8+2=12 \text{ cups}.
\]

\qualcorrect{Answer: 12 cups (Correct)}

\end{minipage}

\end{qualexample}

% ============================================================
% Harmful Historical Interventions
% ============================================================

\clearpage

\vspace{-0.3em}
\subsection{Harmful Historical Interventions}
\label{app:harmful-interventions}
\vspace{-0.3em}

Historical selection is not uniformly beneficial. On GSM8K, replacing the current selector with its historical counterpart after Task 3 rescues approximately 180 incorrect native responses but also damages approximately 70 previously correct ones. The following three examples illustrate different reasoning errors induced by historical selection even when the predictor remains fixed.

% ============================================================
% Example 1: Running and Walking
% ============================================================

\begin{qualexample}{qualred}{
Example 1: Running and Walking 
}

\textbf{Question.}
Dana runs four times as fast as she walks and
skips at half her running speed.
If she skips at 3 miles per hour, how far can
she travel in six hours, spending one-third
of the time running and two-thirds walking?

\smallskip

\noindent
\begin{minipage}[t]{0.475\linewidth}
\vspace{0pt}

\textbf{Native Decoding ($P_3S_3$)}

\smallskip

Dana runs at $3\times2=6$ miles per hour
and walks at $6/4=1.5$ miles per hour.

She spends 2 hours running and 4 hours walking.

Therefore, the total distance is
\[
6\times2+1.5\times4=\boxed{18}.
\]

\qualcorrect{Answer: 18 miles (Correct)}

\end{minipage}
\hfill
\begin{minipage}[t]{0.475\linewidth}
\vspace{0pt}

\textbf{Historical Selector ($P_3S_1$)}

\smallskip

Dana runs at $3\times2=6$ miles per hour.

She spends 2 hours running and 4 hours walking.

She runs 12 miles and walks
\[
3\times4=12 \text{ miles}.
\]

Therefore, the total distance is
\[
12+12=\boxed{24}.
\]

\qualincorrect{Answer: 24 miles (Incorrect)}

\end{minipage}

\end{qualexample}

% ============================================================
% Example 2: TV and Reading
% ============================================================

\begin{qualexample}{qualred}{
Example 2: TV and Reading 
}

\textbf{Question.}
Jim watches TV for 2 hours and then reads
for half as long. He does this three times
per week. How many hours does he spend
watching TV and reading over four weeks?

\smallskip

\noindent
\begin{minipage}[t]{0.475\linewidth}
\vspace{0pt}

\textbf{Native Decoding ($P_3S_3$)}

\smallskip

Jim spends 2 hours watching TV and
1 hour reading each time.

He does this 3 times per week, so
he spends
\[
(2+1)\times3=9
\]
hours per week.

Over four weeks, the total is
\[
9\times4=\boxed{36}.
\]

\qualcorrect{Answer: 36 hours (Correct)}

\end{minipage}
\hfill
\begin{minipage}[t]{0.475\linewidth}
\vspace{0pt}

\textbf{Historical Selector ($P_3S_1$)}

\smallskip

Jim spends 2 hours watching TV
and $2/2=1$ hour reading.

The response incorrectly treats
$2+1=3$ hours as his weekly total.

Over four weeks, the total becomes
\[
3\times4=\boxed{12}.
\]

\qualincorrect{Answer: 12 hours (Incorrect)}

\end{minipage}

\end{qualexample}

% ============================================================
% Example 3: Annual Salary
% ============================================================

\begin{qualexample}{qualred}{
Example 3: Annual Salary 
}

\textbf{Question.}
John earns \$2,000 per week throughout
the year. On the first day of the year,
he receives a one-time \$5,000 award
and a 5\% salary raise.
How much does he earn that year?

\smallskip

\noindent
\begin{minipage}[t]{0.475\linewidth}
\vspace{0pt}

\textbf{Native Decoding ($P_3S_3$)}

\smallskip

His annual base salary is
\[
2000\times52=\$104{,}000.
\]

The 5\% raise adds
\[
104{,}000\times0.05=\$5{,}200.
\]

Including the \$5,000 award,
the total is
\[
104{,}000+5{,}200+5{,}000
=\boxed{\$114{,}200}.
\]

\qualcorrect{Answer: \$114,200 (Correct)}

\end{minipage}
\hfill
\begin{minipage}[t]{0.475\linewidth}
\vspace{0pt}

\textbf{Historical Selector ($P_3S_1$)}

\smallskip

His annual base salary is
\[
2000\times52=\$104{,}000.
\]

The 5\% raise adds
\[
104{,}000\times0.05=\$5{,}200.
\]

However, the response omits
the one-time \$5,000 award:
\[
104{,}000+5{,}200
=\boxed{\$109{,}200}.
\]

\qualincorrect{Answer: \$109,200 (Incorrect)}

\end{minipage}

\end{qualexample}

% ============================================================
% Discussion
% ============================================================

\vspace{1pt}
\textbf{Discussion.}
Together, these examples illustrate both the potential benefits and limitations of historical selection. While historical selection can recover native decoding failures, preserving historical selection decisions indiscriminately may also be detrimental. This motivates the corrective identification procedure in Section~\ref{sec:method-corrective}, which retains historically guided trajectories only when their final responses improve upon those of native decoding.

\section{Training Algorithm}
\label{app:cosi-training}
% \vspace{-0.3em}

Algorithm~\ref{alg:cosi_train} summarizes the training procedure in Section~\ref{sec:method}. At the beginning of task $t$, we initialize the current model from the preceding checkpoint $\theta_{t-1}$, retain a frozen copy as the historical model, and initialize an empty corrective cache $\mathcal{C}_t$. The cache is rebuilt at the beginning of each training interval except the first. Between refreshes, the cached decoding states and historical confidence targets remain fixed, while the current model recomputes its token proposals and confidence scores. After training, we update the replay buffer, and the resulting checkpoint becomes the historical model for the next task.

\textbf{Replay buffer update.}
Following~\citet{lopez2017gradient, chaudhry2018efficient}, we maintain a replay buffer of fixed capacity $M$, balanced across previously learned tasks. After learning task $t$, we randomly subsample stored examples from each previous task and sample examples from $\mathcal{D}_t$, retaining approximately $M/t$ examples per task. This ensures balanced task representation within a fixed replay budget.

\begin{algorithm}[H]
\caption{Training CoSi on task $t$}
\label{alg:cosi_train}
\begin{algorithmic}[1]

\STATE {\bfseries Input:} Frozen historical checkpoint $\theta_{t-1}$,
current-task dataset $\mathcal{D}_t$,
replay buffer $\mathcal{B}_{t-1}$ of capacity $M$,
number of updates $E$,
number of intervals $f$,
and selector-loss coefficient $\alpha$.

\STATE {\bfseries Output:} Updated model $\theta_t$ and replay buffer $\mathcal{B}_t$.

\STATE Initialize $\theta\gets\theta_{t-1}$ and
$\mathcal{C}_t\gets\varnothing$

\STATE $\mathcal{F}\gets\left\{1+\left\lceil jE/f\right\rceil \right\}_{j=1}^{f-1}$ \algcomment{Refresh schedule}

\FOR{$e=1,\ldots,E$}

    \IF{$e\in\mathcal{F}$ and $\mathcal{B}_{t-1}\neq\varnothing$}

        \STATE $\mathcal{C}_t\gets\varnothing$
        \algcomment{Reset corrective cache}

        \FOR{$(\xbm,\ybm)\in\mathcal{B}_{t-1}$}

            \STATE $(\tau^{\mathrm{cur}},\ybm^{\mathrm{cur}})\gets
            \operatorname{Decode}(P_\theta,S_\theta;\xbm)$

            \STATE $(\tau^{\mathrm{hist}},\ybm^{\mathrm{hist}})\gets
            \operatorname{Decode}(P_\theta,S_{\theta_{t-1}};\xbm)$
            \algcomment{Historical intervention}

            \IF{$g(\xbm,\ybm)=1$ as defined in Eq.~\eqref{eq:corrective-gate}}

                \STATE $\mathcal{C}_t\gets\mathcal{C}_t
                \cup\{(\xbm,\tau^{\mathrm{hist}})\}$
                \algcomment{Cache corrective trajectory}

            \ENDIF

        \ENDFOR

    \ENDIF

    \STATE Sample $(\xbm,\ybm)\sim\mathcal{D}_t$

    \STATE Compute $\mathcal{L}_{\mathrm{task}}$ via Eq.~\eqref{eq:denoising-background}

    \STATE $\mathcal{L}_{\mathrm{replay}}\gets 0$,
    $\mathcal{L}_{\mathrm{sel}}\gets 0$

    \IF{$\mathcal{B}_{t-1}\neq\varnothing$}

        \STATE Sample $(\xbm,\ybm)\sim\mathcal{B}_{t-1}$

        \STATE Compute $\mathcal{L}_{\mathrm{replay}}$ via Eq.~\eqref{eq:denoising-background}

    \ENDIF

    \IF{$\mathcal{C}_t\neq\varnothing$}

        \STATE Sample $(\xbm,\tau)\sim\mathcal{C}_t$

        \STATE Sample an eligible block $b$ from $\tau$ and an eligible decoding step $r$ within $b$

        \STATE Compute $\mathcal{L}_{\mathrm{sel}}$ via Eqs.~\eqref{eq:method-current-confidence} and~\eqref{eq:selector-loss}

    \ENDIF

    \STATE Update $\theta$ using Eq.~\eqref{eq:method-objective}
    \algcomment{Joint optimization}

\ENDFOR

\STATE $\theta_t\gets\theta$

\STATE $\mathcal{B}_t\gets
\operatorname{UpdateBuffer}(\mathcal{B}_{t-1},\mathcal{D}_t,M)$

\STATE \textbf{return} $\theta_t,\mathcal{B}_t$

\end{algorithmic}
\end{algorithm}

\section{Proof of the Theoretical Result}
\label{app:proofs}

\textbf{Preliminaries.}
We consider conditional token-distribution models that, given a partially masked input, predict a categorical distribution over the vocabulary at each response position. We do not require the conditional distributions predicted under different masking patterns to correspond to a single joint distribution over complete responses, as the standard masked denoising objective does not explicitly enforce such consistency~\citep{young2022inconsistencies,hennigen2023deriving}.

Throughout this appendix, we consider deterministic, confidence-based block decoding as described in Section~\ref{sec:background-dlm}. Blocks are decoded sequentially from left to right. At each decoding step $r$, the eligible set $U_r$ consists of the remaining masked positions in the active block, and the decoder selects a predetermined number $k_r$ of these positions to reveal. Once revealed, tokens remain fixed throughout decoding.

All decoders considered here share the same initial response canvas, block schedule, reveal counts, and deterministic tie-breaking rule. When token-based early stopping is used, both decoders follow the same stopping rule.

\subsection{Proof of Proposition~\ref{prop:reconstruction-selection}}
\label{app:reconstruction-selection}

\begin{proof}
We prove the proposition by constructing two conditional token-distribution models, $p_A$ and $p_B$, that satisfy the following three properties:
\begin{enumerate}
    \item Both models assign identical probabilities to every masked reference token under every possible corruption of the training example.
    \item Both models make identical greedy token predictions at every decoding state.
    \item Their native decoders generate different responses: one matches the reference response, while the other does not.
\end{enumerate}

The key idea is to construct a decoding state in which both models propose identical token values but assign different confidence scores to an incorrect token proposal. This difference changes which positions are revealed and, consequently, the context available for subsequent predictions, while leaving the quantities directly supervised by the masked denoising objective unchanged.

\textbf{Step 1: Constructing the reference response and decoding state.}
Consider a block $B^\star$ of size $B$ that is decoded over multiple nonempty steps. Let $k$ denote the number of positions revealed at the first decoding step of this block. Since at least one position is revealed and at least one remains masked after this step, we have $1\leq k<B$.

Choose two distinct positions $u,v\in B^\star$ and partition the remaining positions into two disjoint sets $H$ and $F$ such that
\begin{equation}
B^\star = H\cup\{u,v\}\cup F, \quad
|H| = k-1, \quad
|F| = B-k-1.
\end{equation}
Such a partition always exists because $1\leq k<B$. This partition allows us to construct two decoders that both select the $k-1$ positions in $H$ but differ in their choice of the remaining position: one selects $u$, while the other selects $v$. All positions in $F$ remain masked under both decoders at the first decoding step.

Let $a,b,c$ be three distinct ordinary vocabulary tokens, none of which is a mask token or a stopping token. Fix a prompt $\xbm$ and define the corresponding reference response $\ybm$ by
\begin{equation}
y^i=
\begin{cases}
b, & i=v,\\
a, & i\neq v.
\end{cases}
\end{equation}
Thus, the reference response consists entirely of token $a$ except at position $v$, where the reference token is $b$.

Let $\zbm^\star$ denote the decoding state at the beginning of block $B^\star$, in which all preceding blocks contain their reference tokens, while the active and subsequent blocks remain fully masked. We construct both models so that their native decoders reach this common state before their selection decisions diverge.

\textbf{Step 2: Defining the two models.}
We construct two conditional token-distribution models by specifying their outputs at each decoding state. At state $\zbm^\star$, define the token distributions over $(a,b,c)$ for all positions in the active block as follows:
\begin{equation}
\begin{array}{c|ccc|ccc}
& \multicolumn{3}{c|}{p_A^i}
& \multicolumn{3}{c}{p_B^i}\\
\text{Position}
& a & b & c
& a & b & c\\
\hline
i\in H
&0.90&0.05&0.05
&0.90&0.05&0.05\\
u
&0.60&0.20&0.20
&0.60&0.20&0.20\\
v
&0.50&0.10&0.40
&0.70&0.10&0.20\\
i\in F
&0.40&0.30&0.30
&0.40&0.30&0.30
\end{array}
\label{eq:block-counterexample}
\end{equation}
where $p_A^i$ and $p_B^i$ denote $p_A^i(\cdot\mid\xbm,\zbm^\star)$ and $p_B^i(\cdot\mid\xbm,\zbm^\star)$, respectively. The two models assign identical distributions at every position in the active block except $v$. At position $v$, both models assign the same probability to the reference token $b$ but distribute the remaining probability mass differently between tokens $a$ and $c$.

For every other response state $\zbm\neq\zbm^\star$, including all other corruptions of the reference response, we define identical token distributions for both models:
\begin{equation}
p_A^i(\cdot\mid\xbm,\zbm)
=
p_B^i(\cdot\mid\xbm,\zbm)
=
\begin{cases}
(0.10,0.80,0.10), & i=v,\\
(0.80,0.10,0.10), & i\neq v.
\end{cases}
\label{eq:counterexample-other-states}
\end{equation}
We also use these distributions for positions outside the active block at state $\zbm^\star$. By construction, the two models differ only in their token distributions at position $v$ in state $\zbm^\star$. At every other decoding state, both models predict the corresponding reference token at each masked position.

The construction readily extends to larger vocabularies. We scale the displayed probabilities by a common factor $1-\varepsilon$ and distribute the remaining probability mass $\varepsilon$ among the additional vocabulary tokens in the same manner for both models. For sufficiently small $\varepsilon>0$, all greedy token predictions and relevant confidence orderings remain unchanged. For simplicity, the subsequent analysis uses the probabilities of the three-token construction.

\textbf{Step 3: Establishing agreement in reconstruction probabilities.}
Recall that the reference token at position $v$ is $b$. By Equation~\eqref{eq:block-counterexample}, both models assign the same probability to this token:
\begin{equation}
p_A^v(b\mid\xbm,\zbm^\star)
=
p_B^v(b\mid\xbm,\zbm^\star)
=
0.10.
\end{equation}
Although the full token distributions differ at this position, the masked denoising objective depends only on the probability assigned to the reference token at each masked position.

At all other state--position pairs, the token distributions of the two models are identical by construction. Therefore, for every possible corruption $\ybm_s$ of the reference response and every masked position $i\in\mathcal{M}(\ybm_s)$, we have
\begin{equation}
p_A^i(y^i\mid\xbm,\ybm_s)
=
p_B^i(y^i\mid\xbm,\ybm_s).
\label{eq:block-reference-agreement}
\end{equation}
Here, $s$ denotes the masking probability.

Substituting Equation~\eqref{eq:block-reference-agreement} into the masked denoising objective in Equation~\eqref{eq:denoising-background} yields
\begin{equation}
-\frac{1}{sL}
\sum_{i\in\mathcal{M}(\ybm_s)}
\log p_A^i(y^i\mid\xbm,\ybm_s)
=
-\frac{1}{sL}
\sum_{i\in\mathcal{M}(\ybm_s)}
\log p_B^i(y^i\mid\xbm,\ybm_s)
\end{equation}
for every masking probability $s\in(0,1]$ and every corresponding mask realization.

Taking the expectation over the masking process, we obtain
\begin{equation}
\mathcal{L}_{\mathrm{DLM}}(p_A;\xbm,\ybm)
=
\mathcal{L}_{\mathrm{DLM}}(p_B;\xbm,\ybm).
\end{equation}
Thus, the two models incur identical expected masked denoising losses on the training example. More strongly, their reconstruction losses agree pointwise for every possible corruption. Consequently, the expected losses remain equal under any common sampling and weighting scheme for which the expectations are well defined.

\textbf{Step 4: Establishing agreement in greedy token prediction.}
At state $\zbm^\star$, Equation~\eqref{eq:block-counterexample} shows that token $a$ is the unique most probable token at every position in the active block under both models. In particular, despite their different token distributions at position $v$, both models make the same greedy prediction:
\begin{equation}
P_A^v(\xbm,\zbm^\star)
=
P_B^v(\xbm,\zbm^\star)
=
a.
\end{equation}

At all other decoding states, the two models have identical token distributions by construction and therefore make identical greedy predictions. Consequently,
\begin{equation}
P_A^i(\xbm,\zbm)
=
P_B^i(\xbm,\zbm)
\end{equation}
for every decoding state $\zbm$ and every eligible masked position $i$.

Thus, the two models have identical greedy predictors as functions of the decoding state. Under the same decoding configuration, any difference in their generated responses must therefore arise from differences in position selection.

\textbf{Step 5: Establishing disagreement in position selection.}
Before reaching block $B^\star$, both models propose the correct reference tokens at every eligible position and assign identical confidence scores. Under the same decoding schedule and tie-breaking rule, they therefore make identical selection decisions and reach the common state $\zbm^\star$.

We now compare their first selection decisions within block $B^\star$. Since both models propose token $a$ at every eligible position, the native selection score at position $i$ is simply the probability assigned to token $a$.

Under model $A$, the confidence scores satisfy
\begin{equation}
\underbrace{0.90}_{i\in H}
>
\underbrace{0.60}_{i=u}
>
\underbrace{0.50}_{i=v}
>
\underbrace{0.40}_{i\in F}.
\end{equation}
Since the decoder reveals exactly $k$ positions and $|H|=k-1$, the selected set is
\begin{equation}
I_A=H\cup\{u\}.
\end{equation}

Under model $B$, the confidence scores instead satisfy
\begin{equation}
\underbrace{0.90}_{i\in H}
>
\underbrace{0.70}_{i=v}
>
\underbrace{0.60}_{i=u}
>
\underbrace{0.40}_{i\in F}.
\end{equation}
The selected set is therefore
\begin{equation}
I_B=H\cup\{v\}.
\end{equation}
If either $H$ or $F$ is empty, the corresponding term in each ordering is omitted.

Although both decoders reveal exactly $k$ positions, their selected sets differ. Model $A$ reveals position $u$ while leaving position $v$ masked, whereas model $B$ reveals position $v$ and commits the incorrect token $a$ at that position. Consequently, the two decoders reach different partial response states after the first decoding step of block $B^\star$.

\textbf{Step 6: Establishing disagreement in final responses.}
Under model $A$, every token revealed at the first step of block $B^\star$ agrees with its reference value, since the selected set $I_A$ does not contain position $v$. After this step, the decoding state differs from $\zbm^\star$ and cannot return to it because revealed tokens remain fixed.

Equation~\eqref{eq:counterexample-other-states} therefore applies at every subsequent decoding step, ensuring that all remaining token proposals agree with their reference values. In particular, when position $v$ is eventually selected, the predictor proposes the correct token $b$. Consequently, model $A$ generates the reference response:
\begin{equation}
\ybm^A=\ybm.
\end{equation}

Under model $B$, the decoder commits token $a$ at position $v$ during the first step of block $B^\star$, although the reference token at this position is $b$. Since revealed tokens remain fixed throughout decoding, this error cannot be corrected at subsequent steps. Consequently,
\begin{equation}
(\ybm^B)^v=a\neq b=y^v,
\end{equation}
which implies
\begin{equation}
\ybm^B\neq\ybm.
\end{equation}
Neither model proposes a stopping token, so both decoders complete all blocks under the prescribed decoding schedule.

Thus, the two models generate different final responses despite assigning identical probabilities to every masked reference token under every corruption of the training example and having identical greedy predictors at every decoding state.

The construction holds for any block size $B\geq 2$ and any first-step reveal count $1\leq k<B$, regardless of the subsequent reveal counts, provided that the prescribed schedule completes the response. This completes the proof.
\end{proof}

\textbf{Discussion.}
The construction highlights a distinction between token reconstruction and position selection. While the masked denoising objective evaluates the probability assigned to each masked reference token, confidence-based selection compares the probabilities of greedy token proposals across eligible positions. When a proposed token differs from the reference token, its confidence can change without affecting either the reference-token probability or the greedy prediction itself.

Such changes can alter the reveal order and, consequently, the context available for subsequent predictions. Different selection decisions can therefore lead to different final responses even when the greedy predictor remains unchanged. Since standard experience replay applies the same masked denoising objective to historical examples, preserving reconstruction probabilities on these examples alone does not guarantee the preservation of position-selection behavior.

This result does not imply that masked denoising or experience replay necessarily fails to retain useful selection behavior. Rather, it shows that reconstruction agreement alone is insufficient to guarantee such retention. Moreover, the construction concerns conditional token distributions without assuming a specific neural network parameterization or requiring the two models to be global minimizers of the reconstruction objective.

Finally, when each block is decoded in a single step, all eligible positions must be revealed simultaneously. The within-block selection freedom underlying our construction is therefore absent in this special case.

\section{Additional Experimental Details}
\label{appendix:experiment_details}

\subsection{Datasets and Evaluation Protocols}
\label{appendix:datasets}

\begin{table*}[t]
    \centering
    \caption{\textbf{Dataset statistics and evaluation metrics for Multi-domain.}}
    \label{tab:multidomain_datasets}
    \small
    \setlength{\tabcolsep}{6pt}
    \renewcommand{\arraystretch}{1.08}
    \begin{tabular}{llclcl}
        \toprule
        \textbf{Task} & \textbf{Training dataset} & \textbf{\# Train} & \textbf{Test dataset} & \textbf{\# Test} & \textbf{Metric} \\
        \midrule
        Math    & MetaMathQA    & 5,000 & GSM8K         & 1,319 & Accuracy \\
        Code    & OpenCoder     & 2,456 & HumanEval     & 164   & pass@1 \\
        Summary & CNN/DailyMail & 5,000 & CNN/DailyMail & 500   & ROUGE-L \\
        \bottomrule
    \end{tabular}
\end{table*}
\begin{table*}[t]
    \centering
    \small
    \caption{\textbf{Dataset statistics for Spider-Stream.} Tasks are listed in their learning order, following Order 1 of~\citet{chen2023parameterizing}.}
    \label{tab:spiderstream_datasets}
    \setlength{\tabcolsep}{5pt}
    \renewcommand{\arraystretch}{1.08}
    \resizebox{0.68\textwidth}{!}{%
    \begin{tabular}{lccccccccccc@{\hspace{12pt}}r}
        \toprule
        \textbf{Task} & 0 & 1 & 2 & 3 & 4 & 5 & 6 & 7 & 8 & 9 & 10 & \textbf{Total} \\
        \midrule
        \# Train & 2,082 & 330 & 238 & 262 & 296 & 423 & 200 & 354 & 336 & 672 & 212 & 5,405 \\
        \# Test  & 1,049 & 166 & 120 & 133 & 148 & 213 & 101 & 179 & 169 & 336 & 106 & 2,720 \\
        \bottomrule
    \end{tabular}%
    }
    \vspace{-0.6em}
\end{table*}

\textbf{Multi-domain.}
We construct a benchmark comprising three tasks from distinct domains: mathematical reasoning (Math), code generation (Code), and summarization (Summary). Unless otherwise specified, the tasks are learned in the order Math $\rightarrow$ Code $\rightarrow$ Summary. Table~\ref{tab:multidomain_datasets} summarizes the dataset statistics and evaluation metrics.
\begin{itemize}
    \item \textbf{Math.} Following~\citet{sun2025blockwise}, we use 5,000 training examples from MetaMathQA~\citep{yu2024metamath}, a mathematical reasoning dataset constructed by augmenting existing problems with diverse questions and solutions. We evaluate on the full test set of GSM8K~\citep{cobbe2021training}, which contains 1,319 grade-school mathematical word problems. We measure final-answer accuracy by extracting the last numerical value from each generated response and comparing it with the reference answer using exact string matching. Responses without a numerical value are counted as incorrect.

    \item \textbf{Code.} Following~\citet{li2026match}, we use 2,456 training examples derived from OpenCoder~\citep{huang2025opencoder}, each consisting of a programming problem and its corresponding Python solution. We evaluate on HumanEval~\citep{chen2021evaluating}, which contains 164 Python programming problems, and report pass@1 using one generated response per problem. We extract Python code from each response, removing Markdown code fences when present. If the response contains only a function body, we append it to the original function stub. We execute the resulting program against the provided unit tests in an isolated environment with a 10-second timeout. A response is considered correct only if the program passes all unit tests. Invalid programs, execution errors, and timeouts are counted as failures.

    \item \textbf{Summary.} We use CNN/DailyMail~\citep{nallapati2016abstractive}, a news summarization dataset consisting of articles paired with human-written highlights. We train on 5,000 examples and evaluate on a fixed subset of 500 test examples using ROUGE-L~\citep{lin2004rouge}.
\end{itemize}

\textbf{Spider-Stream.}
We adopt Spider-Stream~\citep{chen2023parameterizing}, a continual text-to-SQL benchmark derived from Spider~\citep{yu2018spider}. Unlike Multi-domain, where the underlying task changes across learning stages, Spider-Stream requires the model to continually adapt to different database domains while performing the same generation task. Following the original benchmark protocol, we combine the first six domains into an initial task, followed by ten subsequent tasks with substantially fewer training examples. We use the released training and test splits and adopt the first task order (Order 1). Table~\ref{tab:spiderstream_datasets} summarizes the dataset statistics.

We report execution accuracy (EX), which measures the percentage of generated SQL queries that produce results equivalent to those of the reference queries. Specifically, we execute both queries on the corresponding SQLite database and compare their results using the Spider test-suite result comparator, allowing column permutations and respecting row order when required. Invalid or non-executable queries are counted as incorrect.

\subsection{Prompt Templates}
\label{appendix:prompts}

For each task, we use the same prompt template for training and inference. We format each input as a user message using the model's chat template and append the generation prompt. For clarity, we omit model-specific special tokens from the templates below.

\textbf{Multi-domain.}
Figure~\ref{fig:multidomain_prompts} illustrates the task-specific prompt templates. For Math, we follow the template of~\citet{sun2025blockwise}, which encourages step-by-step reasoning. For Code, we follow~\citet{li2026match} and use the original Python function stubs without additional instructions. For Summary, we prepend a summarization instruction to each news article. If an article exceeds the input length budget, we truncate it from the end while preserving the instruction and chat template.

\textbf{Spider-Stream.}
We use a shared prompt template across all 11 tasks. As illustrated in Figure~\ref{fig:spiderstream_prompt}, we prepend an instruction to the original inputs released by~\citet{chen2023parameterizing}, each containing a database schema and a natural language question. The instruction asks the model to generate only the corresponding SQL query, without explanation.

\begin{figure}[t]
    \centering

    \begin{tcolorbox}[promptmath,title={Math}]
        \small
        Below is an instruction that describes a task. Write a response that appropriately completes the request.

        \medskip
        \#\#\# Instruction:\par
        \mathfield{Question}

        \medskip
        \#\#\# Response: Let's think step by step.
    \end{tcolorbox}

    \begin{tcolorbox}[promptcode,title={Code}]
        \small
        \codefield{Imports, if any}\par
        \codefield{Python function signature}\par
        \hspace*{1em}\texttt{"""}\par
        \hspace*{1em}\codefield{Problem description}\par
        \hspace*{1em}\codefield{Input/output examples, if available}\par
        \hspace*{1em}\texttt{"""}
    \end{tcolorbox}

    \begin{tcolorbox}[promptsummary,title={Summary}]
        \small
        Summarize the following news article. Write only the summary, without an introduction.

        \medskip
        Article:\par
        \sumfield{News article}
    \end{tcolorbox}
    \vspace{-0.3em}
    \caption{\textbf{Prompt templates for Multi-domain.} Colored placeholders denote example-specific content. The Code template illustrates the structure of the original Python function stubs.}
    \label{fig:multidomain_prompts}
\end{figure}

\begin{figure}[t]
    \centering

    \begin{tcolorbox}[promptsuperni,title={Spider-Stream}]
        \small
        Given the database schema and the question below, generate the SQL query that answers the question. Output only the SQL query, without explanation.

        \medskip
        \snifield{Database schema and question}
    \end{tcolorbox}
    \vspace{-0.3em}
    \caption{\textbf{Prompt template for Spider-Stream.} The colored placeholder denotes the database schema and natural language question.}
    \label{fig:spiderstream_prompt}
    \vspace{-0.5em}
\end{figure}

\subsection{Evaluation Metrics}
\label{appendix:metrics}

Following established evaluation protocols in continual learning~\citep{rebuffi2017icarl,lopez2017gradient}, we employ three metrics: final average performance (FA), continual average performance (CA), and backward transfer (BWT).

Let $T$ denote the total number of tasks and $S_{i,t}$ denote the performance on task $i$ after learning task $t$, measured using the corresponding task-specific evaluation metric. The average performance across all tasks learned up to stage $t$ is
\begin{equation}
    A_t = \frac{1}{t}\sum_{i=1}^{t} S_{i,t}.
\end{equation}

\textbf{Final Average Performance (FA).}
FA measures the average performance across all tasks after learning the entire task sequence:
\begin{equation}
    \mathrm{FA} = A_T = \frac{1}{T}\sum_{i=1}^{T} S_{i,T}.
\end{equation}

\textbf{Continual Average Performance (CA).}
CA averages performance across learning stages, capturing how well the model performs throughout the continual learning process:
\begin{equation}
    \mathrm{CA} = \frac{1}{T}\sum_{t=1}^{T} A_t.
\end{equation}

\textbf{Backward Transfer (BWT).}
BWT measures the average change in previous-task performance between initial acquisition and the end of the task sequence:
\begin{equation}
    \mathrm{BWT} = \frac{1}{T-1}\sum_{i=1}^{T-1}
    \left(S_{i,T}-S_{i,i}\right).
\end{equation}
Negative BWT indicates net forgetting, whereas positive BWT indicates an average improvement in previous-task performance.

Higher values are preferable for all three metrics. FA and CA capture both knowledge acquisition (plasticity) and retention (stability), while BWT quantifies the effect of subsequent learning on previously acquired knowledge.

\subsection{Implementation Details}
\label{appendix:implementation}

\begin{table}[t]
    \centering
    \caption{\textbf{Experimental hyperparameters.} Settings are shared across benchmarks unless otherwise specified.}
    \label{tab:optimization_hyperparameters}
    \small
    \begin{tabular}{ll}
        \toprule
        \textbf{Hyperparameter} & \textbf{Value} \\
        \midrule
        \multicolumn{2}{l}{\textit{Model adaptation}} \\
        LoRA rank & 64 \\
        LoRA scaling parameter & 128 \\
        LoRA dropout & 0 \\
        Trainable biases & None \\
        Backbone precision & BF16 \\
        Gradient checkpointing & Enabled \\
        \midrule
        \multicolumn{2}{l}{\textit{Optimization}} \\
        Optimizer & AdamW \\
        Peak learning rate & $2\times10^{-5}$ \\
        Learning rate schedule & Warm-up + cosine decay \\
        Warm-up ratio & 0.05 \\
        AdamW coefficients $(\beta_1,\beta_2)$ & $(0.9, 0.999)$ \\
        Weight decay & 0 \\
        \midrule
        \multicolumn{2}{l}{\textit{Batch configuration}} \\
        Number of GPUs & 8 \\
        Per-GPU batch size & 1 \\
        Gradient accumulation steps & 2 \\
        Effective batch size & 16 \\
        \midrule
        \multicolumn{2}{l}{\textit{Decoding}} \\
        Block size & 32 tokens \\
        Positions revealed per step ($k_r$) & 1 \\
        Max. generation length (Multi-domain) & 512 tokens \\
        Max. generation length (Spider-Stream) & 256 tokens \\
        \bottomrule
    \end{tabular}
    \vspace{-0.8em}
\end{table}

\textbf{Model adaptation and optimization.}
We freeze the pretrained backbone and apply LoRA to all attention and feed-forward projections. We use BF16 precision and gradient checkpointing to reduce memory consumption. We optimize the trainable parameters using AdamW~\citep{loshchilov2017decoupled}, with the optimization hyperparameters summarized in Table~\ref{tab:optimization_hyperparameters}.

Unless otherwise specified, we initialize the trainable adapter from the preceding checkpoint at the beginning of each task and reset the optimizer and learning rate schedule. Both are preserved across corrective refresh intervals within a task. For Multi-domain, we train for one epoch on Math and Summary and two epochs on Code. For Spider-Stream, we train for 40 epochs per task. All compared methods follow the same current-task training schedule unless otherwise specified.

\textbf{Decoding configuration.}
We employ greedy token prediction and confidence-based position selection. By default, we reveal one position per decoding step ($k_r=1$), with the decoding budget set to the maximum generation length. Decoding terminates after completing the first block containing a stopping token, and the response is truncated at the first occurrence of such a token. Unless otherwise specified, we use the same decoding configuration for evaluation and corrective mining.

\textbf{Corrective supervision.}
For each corrective trajectory, we store the prompt, revealed positions, and committed tokens to reconstruct intermediate decoding states, along with the historical confidence scores at all eligible masked positions. We sample corrective examples through repeated shuffled traversals of the corrective set. For each trajectory, we uniformly sample a block containing eligible decoding steps and then uniformly sample an eligible step within that block. Steps with fewer than two eligible masked positions are excluded.

\textbf{Task-specific corrective identification.}
We evaluate the corrective indicator in Equation~\eqref{eq:corrective-gate} using task-specific feedback, with reference responses drawn exclusively from the replay buffer.
\begin{itemize}
    \item \textbf{Math.} To accommodate fractions, radicals, and other mathematical expressions in MetaMathQA, we use symbolic equivalence rather than last-number matching. We extract explicitly marked final answers from the generated and reference responses and determine correctness by checking whether their symbolic difference simplifies to zero. Examples with unsupported reference answers are excluded from corrective mining.

    \item \textbf{Code.} We extract input/output demonstrations from training prompts as execution checks and validate them against the reference implementations. A program passes a check if both its output type and value match the expected output. We retain a historically guided trajectory if its generated program passes both checks while the native program fails at least one. Programs are executed in an isolated environment with a 10-second timeout. Although these checks do not guarantee general program correctness, they provide execution-based feedback without requiring additional annotations. We uniformly sample the Code replay quota from examples with validated checks and use identical buffers across matched replay-based methods to isolate the effect of the learning objective. HumanEval test cases are not used for buffer construction or corrective mining.

    \item \textbf{Summary.} We use ROUGE-L as described in Appendix~\ref{appendix:datasets}, retaining historically guided trajectories whose responses achieve higher scores than those of native decoding.

    \item \textbf{Spider-Stream.} We use the execution-based evaluation protocol described in Appendix~\ref{appendix:datasets}. We retain a historically guided trajectory if its generated SQL query produces results equivalent to those of the reference query while the query generated by native decoding fails to do so.
\end{itemize}

\textbf{Baselines.}
We adapt the following baselines to masked DLMs using the masked denoising objective in Equation~\eqref{eq:denoising-background} and the shared experimental settings described above. Method-specific hyperparameters are selected based on performance on held-out validation sets.
\begin{itemize}
    \item \textbf{Joint training:} Trains the model on the combined training data from all tasks using task-balanced sampling and serves as an offline reference.

    \item \textbf{SeqFT:} Sequentially fine-tunes the model on each task without replay or explicit mechanisms to mitigate forgetting.

    \item \textbf{EWC}~\citep{kirkpatrick2017overcoming}: Penalizes changes to trainable parameters based on their estimated importance to previously learned tasks.

    \item \textbf{LwF}~\citep{li2017learning}: Preserves historical model behavior by distilling the token distributions predicted by the preceding checkpoint on current-task examples.

    \item \textbf{O-LoRA}~\citep{wang2023orthogonal}: Mitigates interference across tasks by learning task-specific updates in approximately orthogonal low-rank subspaces.

    \item \textbf{ER}~\citep{chaudhry2019tiny}: Optimizes the masked denoising objective on both current-task and replay examples, corresponding to CoSi without corrective selector supervision.

    \item \textbf{DER++}~\citep{buzzega2020dark}: Extends ER with a distillation loss that encourages the model to match historical logits on replay examples.

    \item \textbf{SEEKR}~\citep{he2024seekr}: Combines experience replay with output and selective attention distillation to preserve historical knowledge. Attention heads are selected based on task sensitivity and cumulative changes across tasks.
\end{itemize}

\section{Additional Experimental Results}
\label{appendix:experiment_results}

\begin{figure}[t]
    \centering
    \includegraphics[width=0.6\linewidth]{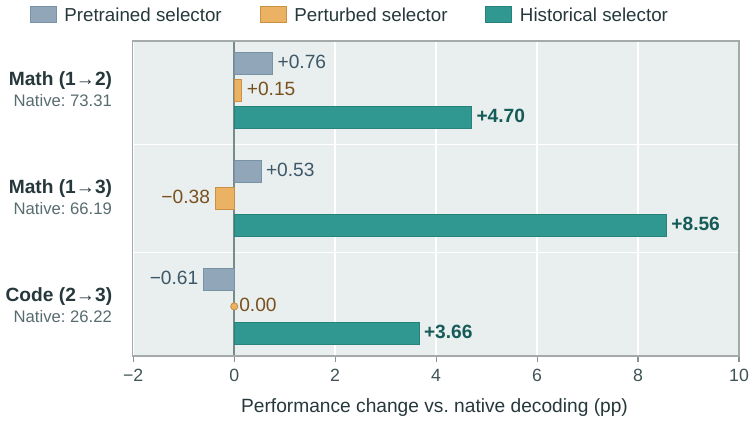}
    \caption{\textbf{Performance recovery under different selector interventions.} For each checkpoint pair $(i,j)$, we retain the current predictor $P_j$ and replace the current selector $S_j$ with the pretrained selector $S_0$, the randomly perturbed selector $\widetilde{S}_j$, or the historical selector $S_i$. Performance changes are measured relative to native decoding $P_jS_j$ in percentage points.}
    \label{fig:selector_controls}
    \vspace{-0.8em}
\end{figure}

% \setlength{\columnsep}{11pt}
% \setlength{\intextsep}{3pt}
% \begin{wrapfigure}{r}{0.49\linewidth}
%     % \vspace{-0.3em}
%     \centering
%     \includegraphics[width=\linewidth]{figure/selector_interventions.pdf}
%     \caption{\textbf{Performance recovery under different selector interventions.} For each checkpoint pair $(i,j)$, we retain the current predictor $P_j$ and replace the current selector $S_j$ with the pretrained selector $S_0$, the randomly perturbed selector $\widetilde{S}_j$, or the historical selector $S_i$. Performance changes are measured relative to native decoding $P_jS_j$ in percentage points.}
%     \label{fig:selector_controls}
%     \vspace{-0.8em}
% \end{wrapfigure}

\subsection{Additional Analysis of Selector Interventions}
\label{app:selector_controls}

In Section~\ref{sec:analysis}, we show that historical selection can substantially recover previous-task performance while keeping the predictor fixed. To investigate whether similar recovery can be achieved through alternative changes to the decoding order, we consider two additional control interventions.

\textbf{Control interventions.}
Both interventions retain the current predictor and modify only the position-selection procedure.
\begin{itemize}
    \item \textbf{Pretrained selector.} Let $S_0$ denote the selector derived from the pretrained model before continual adaptation. Following the intervention procedure in Section~\ref{sec:intervention}, we construct a hybrid decoder $P_jS_0$, in which the pretrained selector scores the token proposals of the current predictor $P_j$ and determines which positions to reveal. This control investigates whether selection behavior acquired during task adaptation offers benefits beyond pretrained selection.

    \item \textbf{Randomly perturbed selector.} To investigate the effect of random changes in the decoding order, we add Gaussian noise to the current selector's log-confidence scores. At decoding step $r$, we compute the perturbed scores as
    \begin{align}
    \tilde c_{\theta_j,r}^{\ell}
    =
    \log c_{\theta_j,r}^{\ell}
    +
    \sigma s_r\epsilon_r^\ell,
    \qquad
    \epsilon_r^\ell\sim\mathcal{N}(0,1),
    \end{align}
    where $s_r$ is the standard deviation of the finite log-confidence scores at the current decoding state and $\sigma$ controls the perturbation magnitude. Positions are selected according to the perturbed scores, while the token proposals remain unchanged. We denote the resulting selector by $\widetilde{S}_j$.

    We calibrate $\sigma$ using 64 training examples from the corresponding previous task, aiming to match the frequency of selection disagreements between the historical and current selectors. This procedure yields $\sigma=0.02$ for all three checkpoint pairs.
\end{itemize}

\vspace{-0.6em}
\textbf{Historical selection provides greater performance recovery than pretrained selection.}
As shown in Figure~\ref{fig:selector_controls}, pretrained selection yields only marginal improvements on Math and slightly degrades performance on Code. In contrast, historical selection consistently improves performance across all three checkpoint pairs. For example, after learning all three tasks, historical selection improves Math accuracy from 66.19\% to 74.75\%, whereas pretrained selection achieves only 66.72\%. These results suggest that selection behavior acquired during previous tasks can remain useful to the evolving predictor.

\textbf{Random perturbations provide limited performance recovery.}
Although random perturbations alter position-selection decisions, they yield little or no improvement over native decoding. Historical selection consistently outperforms the perturbed selector, with the largest difference observed on Math after learning all three tasks (8.94 percentage points).

Taken together, these results suggest that the performance recovery observed in Section~\ref{sec:analysis} arises not merely from changing the decoding order but from leveraging selection behavior acquired during previous tasks. This further motivates the selective use of historical decoding decisions in CoSi.

\vspace{-0.6em}
\subsection{Detailed Analysis of Selector Supervision}
\label{app:selector_supervision}
\vspace{-0.3em}

\begin{figure}[t]
    \vspace{-0.6em}
    \centering
    \includegraphics[width=0.8\linewidth]{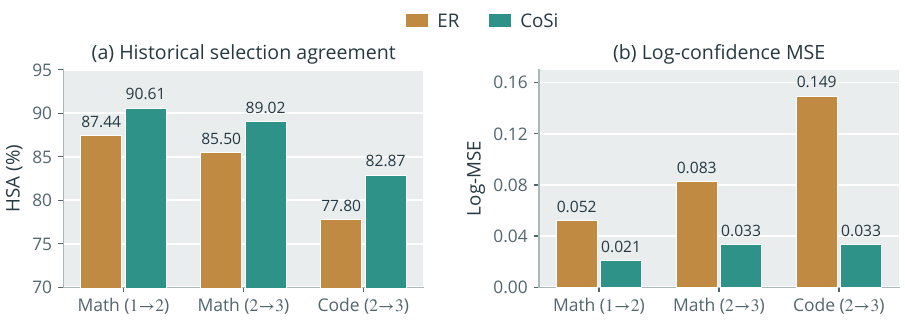}
    \caption{\textbf{Preservation of historical selection behavior on Multi-domain.} We compare ER and CoSi on shared historical decoding states using \textbf{(a)} historical selection agreement and \textbf{(b)} log-confidence MSE. Checkpoint indices $(i,j)$ denote the historical and current checkpoints, respectively. For each method, both selectors score the token proposals of its current predictor.}
    \label{fig:historical_agreement}
    \vspace{-1.2em}
\end{figure}

We further investigate two aspects of corrective selector supervision on Multi-domain: the importance of learning from actual corrective trajectories and the effectiveness of confidence matching in preserving historical selection behavior.

\setlength{\columnsep}{12pt}
\setlength{\intextsep}{3pt}
\begin{wraptable}{r}{0.33\linewidth}
    \centering
    \small
    \vspace{-0.6em}
    \caption{\textbf{Effect of corrective state construction on Multi-domain.} CoSi (Random) uses randomly masked states. Higher is better ($\uparrow$).}
    \label{tab:corrective_states}
    \vspace{-0.3em}
    \setlength{\tabcolsep}{6pt}
    \renewcommand{\arraystretch}{1.08}
    \resizebox{\linewidth}{!}{%
    \begin{tabular}{@{}lccc@{}}
        \toprule
        \textbf{Method} & FA $\uparrow$ & CA $\uparrow$ & BWT $\uparrow$ \\
        \midrule
        ER & 46.44 & 61.83 & -4.76 \\
        CoSi (Random) & 48.88 & 62.43 & -0.35 \\
        CoSi & \textbf{49.76} & \textbf{62.77} & \textbf{+1.14} \\
        \bottomrule
    \end{tabular}%
    }
    \vspace{-0.8em}
\end{wraptable}

\textbf{Learning from corrective trajectories improves knowledge retention.}
A natural question is whether learning from actual decoding trajectories provides benefits beyond supervision on randomly masked states. To investigate this, we construct a variant of CoSi that randomly permutes the reveal order within each block of an accepted corrective trajectory, preserving the final response, block structure, and masking ratio at each step. We recompute historical confidence targets on the resulting states while keeping the corrective identification procedure and training objective unchanged.

As shown in Table~\ref{tab:corrective_states}, random masking improves upon ER across all three metrics. However, learning from actual corrective trajectories further improves FA and BWT by 0.88 and 1.49 points, respectively. These results suggest that, beyond identifying corrective examples, learning from intermediate decoding states encountered under beneficial historical selection provides additional retention benefits.

\textbf{CoSi better preserves historical selection behavior.}
Having examined the choice of supervision states, we now assess the effectiveness of explicit selector supervision in preserving historical selection behavior. To this end, we compare ER and CoSi on shared decoding states sampled from native trajectories generated by historical checkpoints on held-out test examples. For each example, we sample up to 16 decoding states with at least two eligible masked positions.

For each method, the current and historical selectors score the same token proposals from the corresponding current predictor. We measure historical selection agreement (HSA), defined as the proportion of sampled states in which the two selectors choose the same position, and log-confidence MSE, defined as the mean squared difference between their log-confidence scores across eligible positions. We average both metrics across sampled states within each example and then across examples. When ER and CoSi have different preceding checkpoints, we evaluate both methods against both historical references and average the results to ensure a common evaluation protocol.
As shown in Figure~\ref{fig:historical_agreement}, CoSi consistently achieves higher HSA and lower log-confidence MSE than ER across all evaluated task transitions. On average, CoSi improves HSA from 83.58\% to 87.50\% and reduces log-confidence MSE by approximately 69\%. Notably, the largest improvements in both metrics are observed on Code. These findings provide direct evidence that explicit selector supervision better preserves historical selection decisions and confidence scores than standard experience replay alone.

\setlength{\columnsep}{12pt}
\setlength{\intextsep}{3pt}
\begin{wraptable}{r}{0.28\linewidth}
    \centering
    \small
    \vspace{-0.6em}
    \caption{\textbf{Historical selector restoration on GSM8K.} We restore the shared Math-stage selector while keeping each final predictor fixed. $\Delta$ denotes the change in accuracy in percentage points.}
    \label{tab:historical_restoration}
    % \vspace{-0.3em}
    \setlength{\tabcolsep}{5pt}
    \renewcommand{\arraystretch}{1.10}
    \resizebox{\linewidth}{!}{%
    \begin{tabular}{@{}lccc@{}}
        \toprule
        \textbf{Method} & \textbf{Native} & \textbf{Historical}
        & $\boldsymbol{\Delta}$ \\
        \midrule
        ER   & 76.27 & 79.45 & $+3.18$ \\
        CoSi & \textbf{79.53} & 79.23 & $-0.30$ \\
        \bottomrule
    \end{tabular}%
    }
    % \vspace{-0.8em}
\end{wraptable}

\textbf{CoSi reduces the benefit of historical selector restoration.}
Having shown that CoSi better preserves historical selection behavior, we further examine whether this preservation reduces the performance gains obtainable through historical selector restoration. To this end, we repeat the historical-selector intervention described in Section~\ref{sec:intervention} on the final checkpoints of ER and CoSi. As shown in Table~\ref{tab:historical_restoration}, restoring the historical selector improves ER's accuracy by 3.18 percentage points but yields no net improvement for CoSi. Moreover, historical selection recovers a smaller proportion of native failures under CoSi than under ER (20.00\% vs.\ 29.39\%). Together with the results in Figure~\ref{fig:historical_agreement}, these findings suggest that corrective selector supervision helps incorporate beneficial historical selection behavior into native decoding.

\vspace{-0.6em}
\subsection{Hyperparameter Sensitivity}
\label{app:hyperparameter_sensitivity}
\vspace{-0.3em}

\begin{figure}[t]
    \vspace{-0.8em}
    \centering
    \includegraphics[width=0.56\linewidth]{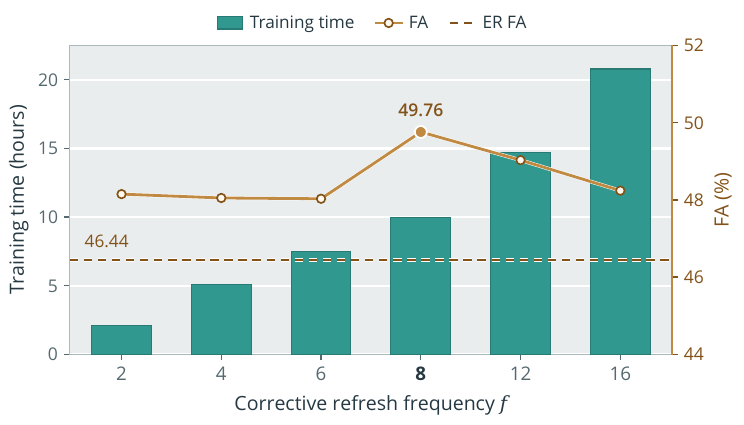}
    \caption{\textbf{Performance--efficiency trade-off across corrective refresh frequencies on Multi-domain.} The bars represent total training time, while the solid line shows final average performance (FA). The dashed line indicates the FA of ER.}
    \label{fig:frequency}
    \vspace{-0.8em}
\end{figure}

\begin{figure}[t]
    \centering
    \vspace{-0.3em}
    \includegraphics[width=\linewidth]{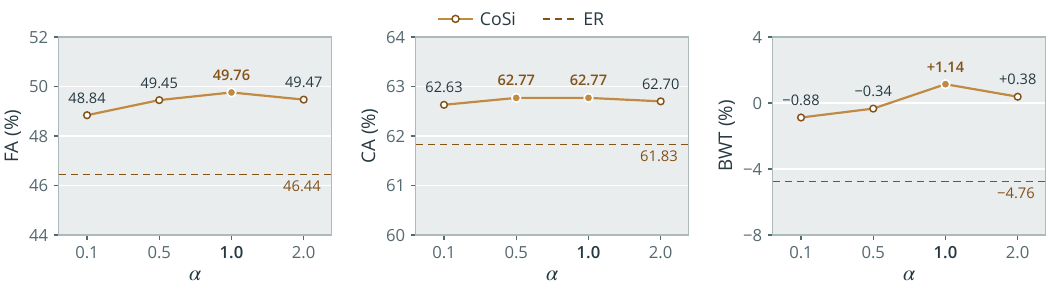}
    \vspace{-1.7em}
    \caption{\textbf{Sensitivity to the selector-loss coefficient on Multi-domain.} Dashed lines indicate the performance of ER.}
    \label{fig:selector_coefficient}
    \vspace{-1.4em}
\end{figure}

\textbf{Sensitivity to the corrective refresh frequency.}
We investigate the trade-off between continual learning performance and training efficiency by varying the number of training intervals $f \in \{2,4,6,8,12,16\}$ while keeping all other hyperparameters fixed. We estimate total training time by summing the optimization and corrective mining times across all tasks, including checkpoint operations and outcome evaluation. All experiments are conducted on eight NVIDIA RTX A5000 GPUs.

As shown in Figure~\ref{fig:frequency}, training time increases with $f$, primarily due to corrective mining, while performance varies non-monotonically. CoSi achieves the highest FA at $f=8$ while requiring 32.3\% and 52.0\% less training time than the configurations with $f=12$ and $f=16$, respectively. These findings suggest that more frequent corrective refreshes do not necessarily improve performance despite incurring higher computational costs. \emph{CoSi also achieves higher FA than ER across all tested frequencies}, with an improvement of 1.71 points even with a single corrective refresh per subsequent task ($f=2$). Overall, smaller values of $f$ offer computationally cheaper alternatives, while $f=8$ provides a favorable balance between performance and training efficiency.
% Based on these results, we adopt $f=8$ as the default configuration.

\textbf{Sensitivity to the selector-loss coefficient.}
We investigate the effect of the coefficient $\alpha$, which controls the contribution of selector supervision to the overall training objective. Specifically, we vary $\alpha \in \{0.1, 0.5, 1, 2\}$ while fixing the corrective refresh frequency at $f=8$. As shown in Figure~\ref{fig:selector_coefficient}, CoSi achieves higher FA, CA, and BWT than ER across all tested values of $\alpha$, with FA and CA varying by less than one point. Increasing $\alpha$ from $0.1$ to $1$ improves BWT from $-0.88$ to $+1.14$, suggesting that greater emphasis on selector supervision can help mitigate forgetting. However, further increasing $\alpha$ to $2$ leads to a slight decline in all three metrics. Overall, CoSi remains effective across a range of selector-loss coefficients.
% Based on these results, we adopt $\alpha=1$ as the default setting.

\vspace{-0.3em}
\subsection{Efficiency and Generalization across Decoding Schedules}
\label{app:decoding_schedule}

As described in Section~\ref{sec:exp-setup} and Appendix~\ref{appendix:implementation}, our default decoding configuration reveals one position per decoding step ($k_r=1$) during both corrective mining and inference. However, DLMs can reveal multiple positions simultaneously to reduce computational costs. Since CoSi learns selection behavior from mined trajectories, we also investigate whether this behavior remains beneficial under different inference schedules. To this end, we independently vary the reveal counts during corrective mining ($k_r^{\mathrm{mine}}$) and inference ($k_r^{\mathrm{inf}}$) while keeping all other hyperparameters fixed.

\begin{figure}[t]
    \centering
    \vspace{-0.3em}
    \includegraphics[width=\linewidth]{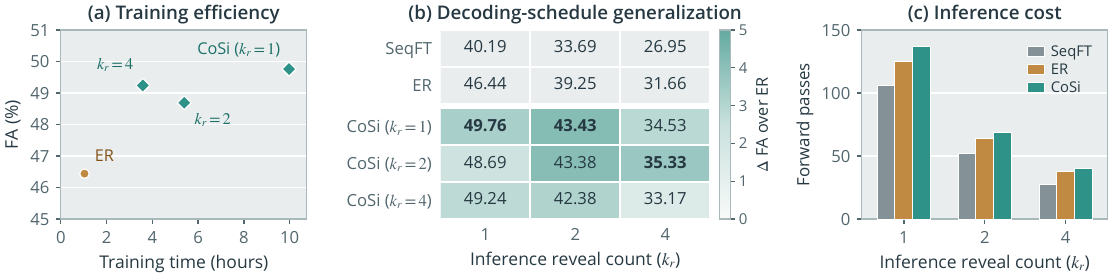}
    \vspace{-1.6em}
    \caption{\textbf{Efficiency and generalization across decoding schedules on Multi-domain.} \textbf{(a)} Training time and FA across corrective mining schedules, with inference fixed at $k_r^{\mathrm{inf}}=1$. \textbf{(b)} FA across mining and inference schedules, with cell colors indicating improvements over ER under the same inference schedule and bold values denoting the highest FA in each column. \textbf{(c)} Average number of predictor forward passes per test example across inference schedules, with CoSi trained using $k_r^{\mathrm{mine}}=1$.}
    \label{fig:decoding_schedule}
    \vspace{-2.0em}
\end{figure}

\textbf{CoSi enables efficient corrective mining.}
As shown in Figure~\ref{fig:decoding_schedule}(a), revealing more positions per decoding step during corrective mining substantially reduces training time while maintaining competitive performance. In particular, increasing $k_r^{\mathrm{mine}}$ from 1 to 4 reduces total training time by 64.0\%, with only a 0.52-point reduction in FA. Despite this reduced computational budget, CoSi achieves an FA 2.80 points higher than that of ER. These results suggest that useful corrective supervision can be obtained from shorter decoding trajectories, offering a practical way to reduce computational overhead.

\textbf{Corrective selector supervision generalizes across decoding schedules.}
Beyond training efficiency, we examine whether the benefits of corrective selector supervision extend to different inference schedules. As shown in Figure~\ref{fig:decoding_schedule}(b), although revealing more positions per inference step reduces the absolute performance of all methods, CoSi maintains its FA advantage over SeqFT and ER across the configurations shown. Notably, matching the decoding schedules used during corrective mining and inference does not necessarily yield the best performance. For example, at $k_r^{\mathrm{inf}}=4$, CoSi trained with $k_r^{\mathrm{mine}}=2$ achieves the highest FA, outperforming ER by 3.67 points. These results suggest that the benefits of corrective selector supervision are not restricted to the decoding schedule used during mining.

\textbf{CoSi retains its performance advantage under reduced inference budgets.}
To further characterize the performance--efficiency trade-off at inference time, we measure the average number of predictor forward passes per test example. As shown in Figure~\ref{fig:decoding_schedule}(c), for CoSi trained with $k_r^{\mathrm{mine}}=1$, increasing $k_r^{\mathrm{inf}}$ from 1 to 4 reduces the average number of forward passes from 137.23 to 39.98, corresponding to a reduction by a factor of 3.43. Despite this reduction, CoSi maintains a 2.87-point FA advantage over ER under the same inference schedule.

\textbf{Practical recommendations.}
These findings highlight the flexibility of CoSi in accommodating different computational budgets. Since all methods evaluated in this analysis achieve their highest FA at $k_r^{\mathrm{inf}}=1$, we adopt this setting for our main comparisons to evaluate continual learning performance under a common decoding schedule. We also use $k_r^{\mathrm{mine}}=1$ for CoSi, as it achieves the highest FA among the tested mining schedules under this inference configuration. Under limited training budgets, $k_r^{\mathrm{mine}}=4$ offers a favorable trade-off between performance and training efficiency. When both training and inference efficiency are important, $k_r^{\mathrm{mine}}=2$ provides an attractive alternative, maintaining its performance advantage across different inference schedules. Practitioners can thus adjust the mining and inference schedules independently according to their computational constraints and performance requirements.

\vspace{-0.3em}
\subsection{Effect of Additional Computation and Replay Capacity}
\label{app:compute_memory}

\setlength{\columnsep}{11pt}
\setlength{\intextsep}{3pt}
\begin{wrapfigure}{r}{0.49\linewidth}
    \centering
    \vspace{-0.6em}
    \includegraphics[width=\linewidth]{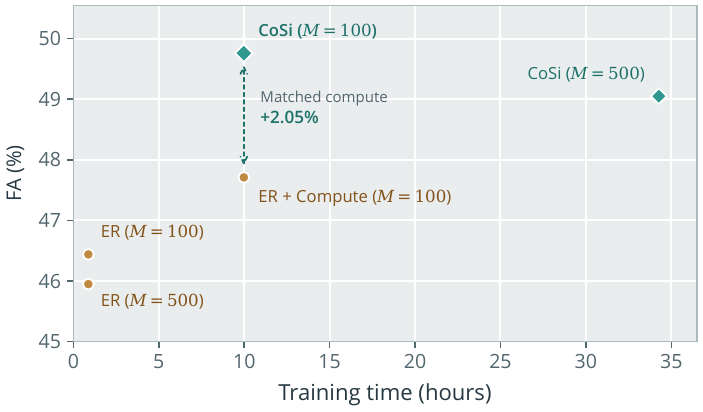}
    \caption{\textbf{Effect of additional computation and replay capacity on Multi-domain.} We compare FA across different computational budgets and replay capacities.}
    \label{fig:compute_memory}
    \vspace{-0.8em}
\end{wrapfigure}

Since CoSi incurs additional computational costs for corrective mining, one may question whether its performance gains over ER stem simply from increased training computation rather than explicit selector supervision. To investigate this possibility, we introduce ER + Compute, which increases the number of optimization steps to approximately match the training cost of CoSi with $M=100$. We also evaluate ER and CoSi with replay capacities of $M=100$ and $M=500$ to examine whether increasing the number of replay examples provides similar benefits.

\textbf{CoSi makes more effective use of additional computation.}
As shown in Figure~\ref{fig:compute_memory}, although increasing the optimization budget of ER improves its FA, CoSi achieves an FA 2.05 points higher under approximately the same computational budget. This highlights the importance of how additional computation is used rather than simply how much is available. This finding is consistent with our theoretical analysis in Section~\ref{sec:theory}, which shows that preserving token reconstruction alone does not guarantee the preservation of position selection. Rather than allocating additional computation to the same reconstruction objective, CoSi identifies beneficial historical selection decisions and explicitly supervises the model to reproduce them, thereby targeting a potential source of forgetting not directly addressed by standard ER.

\textbf{Increasing replay capacity alone provides limited benefits.}
Increasing the replay capacity of ER from 100 to 500 examples does not improve its FA. One possible explanation is that, under a fixed optimization budget and replay batch size, a larger buffer increases the diversity of replay examples but reduces the frequency with which individual examples are revisited. For masked DLMs, repeatedly replaying the same example can provide diverse reconstruction signals through different masking patterns. Nevertheless, CoSi achieves higher FA than ER at both replay capacities, with improvements of 3.32 and 3.10 points at $M=100$ and $M=500$, respectively. Notably, CoSi with $M=100$ outperforms ER with $M=500$ despite storing only one-fifth as many replay examples. Together, these results highlight the importance of what is preserved during continual learning, beyond the amount of computation or replay data available.

\begin{figure}[t]
    \centering
    \vspace{-0.6em}
    \includegraphics[width=0.78\linewidth]{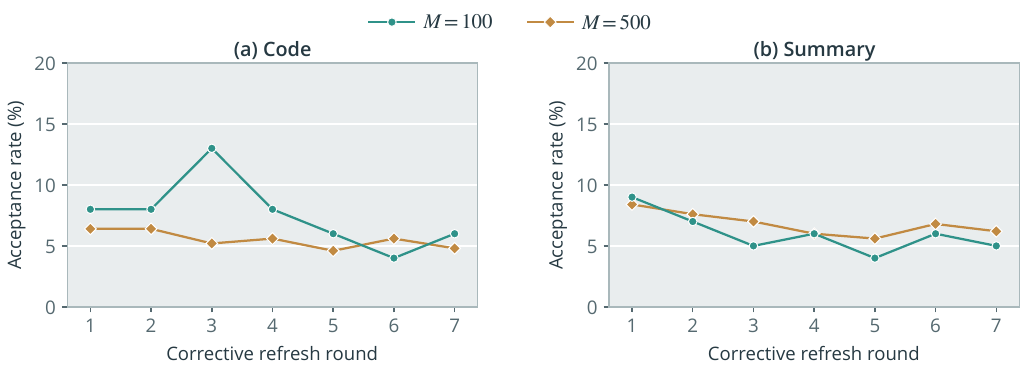}
    \vspace{-0.3em}
    \caption{\textbf{Availability of corrective trajectories on Multi-domain.} We report the proportion of replay examples identified as corrective at each refresh during training on Code and Summary for two replay capacities ($M=100$ and $M=500$).}
    \label{fig:corrective_availability}
    \vspace{-1.8em}
\end{figure}

\textbf{Availability of corrective trajectories.}
Complementing the performance comparison across replay capacities, we examine the availability of corrective trajectories throughout continual learning. As shown in Figure~\ref{fig:corrective_availability}, CoSi identifies corrective trajectories at every refresh during training on Code and Summary at both replay capacities. Increasing the replay capacity from 100 to 500 yields substantially more corrective trajectories across refreshes (431 compared with 95), while the overall acceptance rates remain comparable (6.16\% and 6.79\%, respectively). Although a larger replay buffer expands the pool of available corrective trajectories, the number of optimization steps remains unchanged. These observations highlight the continued availability of beneficial historical selection decisions throughout training, even with a small replay buffer.

\vspace{-0.6em}
\subsection{Performance Dynamics over Long Task Sequences}
\label{app:long_task_sequences}
\vspace{-0.3em}

To further assess the effectiveness of CoSi over long task sequences, we examine how performance evolves across the 11 learning stages of Spider-Stream. This analysis complements FA by revealing how each method performs as the number of learned tasks increases, rather than focusing solely on final performance.

\begin{figure}[t]
    \centering
    \vspace{-0.6em}
    \includegraphics[width=0.83\linewidth]{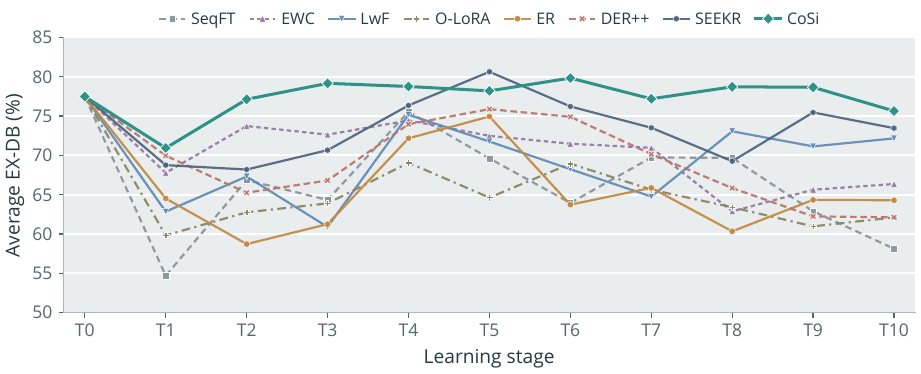}
    \caption{\textbf{Performance across learning stages on Spider-Stream.} We report the average execution accuracy across all learned tasks after each learning stage.}
    \label{fig:spider_performance}
    \vspace{-1.3em}
\end{figure}

As shown in Figure~\ref{fig:spider_performance}, CoSi achieves the highest average performance at nine of the ten subsequent learning stages. While most baselines exhibit substantial performance fluctuations, CoSi maintains relatively stable average performance of approximately 77--80\% from T2 to T9. Its performance advantage persists through the final learning stage, highlighting the sustained benefits of corrective selector supervision as the number of learned tasks increases.

\vspace{-0.6em}
\subsection{Robustness to Task Order}
\label{app:order}
\vspace{-0.3em}

We investigate whether the effectiveness of CoSi and our empirical findings on historical selection generalize across different task orders. To this end, we consider two alternative task sequences on Multi-domain: Summary $\rightarrow$ Code $\rightarrow$ Math and Code $\rightarrow$ Math $\rightarrow$ Summary, while keeping the training configurations and method-specific hyperparameters unchanged.

\setlength{\columnsep}{11pt}
\setlength{\intextsep}{3pt}
\begin{wrapfigure}{r}{0.46\linewidth}
    \vspace{-0.6em}
    \centering
    \includegraphics[width=\linewidth]{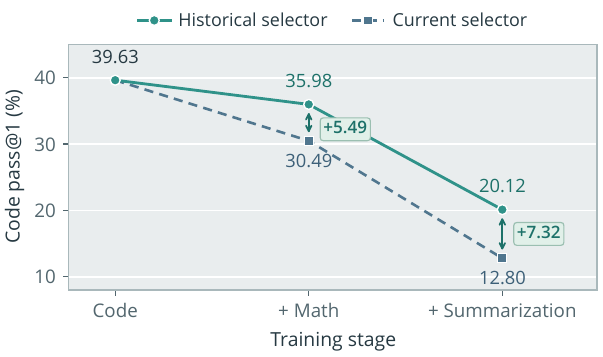}
    \caption{\textbf{Performance recovery through historical selection under an alternative task order (Code $\rightarrow$ Math $\rightarrow$ Summary).} At each learning stage, we compare native decoding with decoding guided by the Code-stage selector, keeping the current predictor fixed.}
    \label{fig:order4_intervention}
    \vspace{-0.8em}
\end{wrapfigure}

\textbf{The benefits of historical selection extend across task orders.}
To further examine whether our empirical findings in Section~\ref{sec:analysis} generalize across task orders, we repeat the historical-selector intervention for the sequence Code $\rightarrow$ Math $\rightarrow$ Summary. By placing Code first, we investigate whether historical selection can also recover performance on a different initial task. As shown in Figure~\ref{fig:order4_intervention}, restoring the Code-stage selector while keeping the current predictor fixed improves Code pass@1 by 5.49 and 7.32 percentage points after learning Math and Summary, respectively. After all three tasks have been learned, historical selection increases Code pass@1 from 12.80\% to 20.12\%, recovering more than a quarter of the performance lost during sequential fine-tuning. These findings provide further evidence that historical selection can remain beneficial across task transitions and that its ability to recover previous-task performance is not specific to mathematical reasoning or the original task order.

\textbf{CoSi consistently improves continual learning performance across task orders.}
As shown in Table~\ref{tab:order_robustness}, CoSi outperforms both SeqFT and ER on all three metrics across the three task orders. Compared with ER, CoSi improves FA and BWT by an average of 2.73 and 3.13 points, respectively. Notably, the lowest FA achieved by CoSi (48.78) exceeds the highest FA achieved by ER (46.82). Moreover, CoSi achieves nearly zero mean BWT across the three orders, indicating negligible net forgetting on average. These results suggest that the benefits of corrective selector supervision are not restricted to a particular task order.

\begin{table*}[t]
\vspace{-0.5em}
    \centering
    \small
    \caption{\textbf{Robustness to task order on Multi-domain.} We evaluate three task orders under consistent training configurations. ER and CoSi use identical replay buffers within each order. $\uparrow$ indicates that higher values are better. The best results are shown in bold.}
    \label{tab:order_robustness}
    \setlength{\tabcolsep}{3pt}
    \renewcommand{\arraystretch}{1.04}
    \resizebox{0.83\textwidth}{!}{%
    \begin{tabular}{@{}l@{\hspace{8pt}}ccc@{\hspace{6pt}}ccc@{\hspace{6pt}}ccc@{\hspace{6pt}}ccc@{}}
        \toprule
        \multirow{2}{*}{\textbf{Method}}
        & \multicolumn{3}{c}{\textbf{Math $\to$ Code $\to$ Sum}}
        & \multicolumn{3}{c}{\textbf{Sum $\to$ Code $\to$ Math}}
        & \multicolumn{3}{c}{\textbf{Code $\to$ Math $\to$ Sum}}
        & \multicolumn{3}{c}{\textbf{Average}} \\
        \cmidrule(lr){2-4}
        \cmidrule(lr){5-7}
        \cmidrule(lr){8-10}
        \cmidrule(lr){11-13}
        & FA $\uparrow$ & CA $\uparrow$ & BWT $\uparrow$
        & FA $\uparrow$ & CA $\uparrow$ & BWT $\uparrow$
        & FA $\uparrow$ & CA $\uparrow$ & BWT $\uparrow$
        & FA $\uparrow$ & CA $\uparrow$ & BWT $\uparrow$ \\
        \midrule
        SeqFT
        & 40.19 & 58.36 & -12.97
        & 44.05 & 35.07 & -4.35
        & 38.26 & 44.09 & -15.84
        & 40.83 & 45.84 & -11.05 \\
        ER
        & 46.44 & 61.83 & -4.76
        & 46.25 & 36.33 & -2.81
        & 46.82 & 47.01 & -1.76
        & 46.50 & 48.39 & -3.11 \\
        CoSi
        & \textbf{49.76} & \textbf{62.77} & \textbf{+1.14}
        & \textbf{49.15} & \textbf{38.03} & \textbf{-1.19}
        & \textbf{48.78} & \textbf{48.79} & \textbf{+0.11}
        & \textbf{49.23} & \textbf{49.86} & \textbf{+0.02} \\
        \bottomrule
    \end{tabular}%
    }
    \vspace{-1.8em}
\end{table*}

\vspace{-0.6em}
\section{Discussion, Limitations, and Future Work}
\label{app:discussion}

\subsection{Discussion and Broader Implications}
\vspace{-0.3em}

\textbf{Understanding forgetting beyond token prediction.}
Our findings highlight the importance of distinguishing between the predictor, which proposes token values, and the selector, which determines which positions to reveal. As demonstrated in Section~\ref{sec:analysis}, restoring historical selection can recover substantial previous-task performance while keeping the predictor fixed. Complementing this empirical finding, Proposition~\ref{prop:reconstruction-selection} establishes that even preserving reconstruction probabilities and greedy token predictions does not guarantee the preservation of generation behavior. Together, these results suggest that a decline in generation performance may reflect not only a loss of token-prediction capabilities but also a reduced ability to utilize those capabilities through position selection. However, because the predictor and selector are coupled through shared model parameters and evolving decoding states, the performance recovered by restoring either function does not necessarily quantify its individual contribution to forgetting. A more complete understanding of forgetting in DLMs therefore requires examining how these two functions interact and evolve during continual adaptation.

\textbf{Implications beyond continual learning.}
The discrepancy between token reconstruction and position selection established in Proposition~\ref{prop:reconstruction-selection} is not specific to continual learning. Recent studies have investigated the mismatch between random masking during training and model-dependent decoding trajectories during inference, motivating planner-aware and trajectory-aware training objectives~\citep{peng2026planner,madeira2026trajectory}. Our findings provide a complementary perspective by showing that selection behavior acquired during task adaptation can remain useful even as the predictor evolves. This raises the broader question of how different adaptation procedures, such as instruction tuning, domain adaptation, and reinforcement learning, affect token prediction and position selection. The selector--predictor interventions introduced in this work provide a diagnostic tool for examining how changes in the predictor, the selector, and their interaction affect generation performance. Beyond mitigating forgetting, explicitly supervising position selection may offer opportunities to improve model adaptation, generation quality, and decoding efficiency.

\vspace{-0.3em}
\subsection{Limitations and Future Directions}
\vspace{-0.3em}

\textbf{Computational overhead.}
Corrective mining incurs additional training costs because it requires both native and historically guided decoding. Nevertheless, CoSi achieves higher FA than ER under approximately matched computational budgets, suggesting that allocating additional computation to selector supervision is more effective than simply increasing the number of reconstruction-based optimization steps in this setting. Moreover, reducing the corrective refresh frequency or revealing multiple positions per decoding step (e.g., $k_r^{\mathrm{mine}}=4$) can substantially reduce training costs while retaining much of the performance benefit (Appendices~\ref{app:hyperparameter_sensitivity}--\ref{app:decoding_schedule}). Further improvements in mining efficiency could be achieved through accelerated decoding and KV caching~\citep{wu2026fastdllmv1}, selective mining of replay examples, lightweight historical selectors, and adaptive refresh strategies. At inference time, CoSi requires no additional model or decoding operations, although actual computational costs may vary across methods due to differences in response lengths and early-stopping behavior. These considerations motivate the development of selection policies that balance knowledge retention, generation quality, and computational efficiency.

% \textbf{Task dependence of position selection.}
% The importance of position selection may vary across tasks. For tasks involving complex dependencies among response tokens, such as mathematical reasoning and code generation, the order in which tokens are revealed can substantially influence the context available for subsequent predictions. In contrast, classification tasks with single-token or few-token labels may offer fewer opportunities to make meaningful position-selection decisions.

% \textbf{Reliability and availability of task-specific feedback.}
% CoSi identifies corrective trajectories by comparing the quality of native and historically guided responses using task-specific feedback. While mathematical reasoning and code generation offer relatively concrete correctness signals, evaluating open-ended generation is more challenging. Nevertheless, \emph{our component ablation shows that explicit selector supervision remains beneficial even without corrective identification}, suggesting that historical selection can provide useful supervision without outcome-based feedback. Learned reward models, preference-based feedback, or human evaluation could extend corrective identification to tasks for which reliable automatic evaluation metrics are unavailable.

\textbf{Compatibility with other continual learning methods.}
In this work, we build CoSi on standard experience replay to isolate the benefits of corrective selector supervision. However, the proposed objective could also be integrated with other continual learning strategies, such as parameter regularization, knowledge distillation, and advanced replay mechanisms. Such combinations may further improve continual learning performance by addressing different aspects of forgetting. Investigating how these approaches interact with corrective selector supervision is a promising direction for future work.

\textbf{Separating the predictor and selector.}
While our work focuses on DLMs in which the predictor and selector share model parameters, recent studies have explored architectures that parameterize these two functions separately~\citep{liu2025think,mohamud2026adaptive,sakurai2026makes}. Such architectures offer greater flexibility for continual learning by allowing the predictor and selector to be adapted and regularized independently, potentially reducing interference between token prediction and position selection. Nevertheless, even with separate parameters, the predictor and selector remain coupled through the decoding trajectory, and preserving either function alone may be insufficient to prevent forgetting. An open question is whether architectural separation can facilitate more targeted and effective continual learning strategies.

\textbf{Scope and generalizability.}
Given the rapid development of diffusion language models and continual learning, we focus our empirical evaluation on \emph{representative} DLM architectures, benchmarks, and continual learning baselines. Our primary objective is to \emph{understand how position selection affects forgetting and how this understanding can inform the design of continual learning methods}. Our investigation focuses on masked DLMs with confidence-based monotone unmasking under supervised continual adaptation. However, the importance of position selection and the effectiveness of corrective supervision may vary across architectures, decoding strategies, and adaptation procedures. Extending this investigation to emerging architectures, alternative decoding strategies such as stochastic decoding and remasking, and broader continual learning settings involving full-parameter fine-tuning, reinforcement learning, or adaptation without explicit task boundaries could provide a more comprehensive understanding of forgetting in DLMs.

\end{document}